\documentclass{article} %
\usepackage{iclr2027_conference,times}

\usepackage{amsmath,amsfonts,bm}

\def\eqref#1{equation~\ref{#1}}

\def\1{\bm{1}}

\DeclareMathAlphabet{\mathsfit}{\encodingdefault}{\sfdefault}{m}{sl}
\SetMathAlphabet{\mathsfit}{bold}{\encodingdefault}{\sfdefault}{bx}{n}

\usepackage{hyperref}
\usepackage{url}

\usepackage{booktabs}
\usepackage{multicol}
\usepackage{multirow}
\usepackage{graphicx}
\usepackage{xcolor}
\usepackage{cleveref}
\usepackage{wrapfig}
\usepackage{enumitem}
\newcommand{\model}{\textbf{\emph{OneField}}}

\title{OneField: A Shared Embedding Space for NeRFs and 3D Gaussian Splatting}

\author{%
Filippo Bartolucci$^{1}$,
Andrea Amaduzzi$^{1}$,
Pierluigi Zama Ramirez$^{2}$, \\
\textbf{Luigi Di Stefano$^{1}$,
Giuseppe Lisanti$^{1}$} \\
\\
$^{1}$University of Bologna, Italy \\
$^{2}$Ca' Foscari University of Venice, Italy \\
\\
\texttt{\{filippo.bartolucci3,andrea.amaduzzi4\}@unibo.it} \\
\texttt{pier.zamaramirez@unive.it} \\
\texttt{\{luigi.distefano,giuseppe.lisanti\}@unibo.it} \\
\\
{\hypersetup{pdfborder={0 0 0}}\href{https://filippobartolucci.github.io/onefield/}{\textcolor[rgb]{0.0,0.4,0.8}{\texttt{https://filippobartolucci.github.io/onefield}}}}
}

\iclrfinalcopy
\usepackage{etoolbox}
\makeatletter
\patchcmd{\@maketitle}
  {Published as a conference paper at ICLR 2027}
  {Preprint. Accepted at ICLR 2027}
  {}{}
\makeatother

\begin{document}

\maketitle

\begin{abstract}
Radiance fields are a data modality where an object is stored as a function of space. 
Recent encoders read that function directly to perform classification, retrieval, segmentation, and language-based tasks.
A radiance field is commonly stored in one of two formats: Neural Radiance Fields (NeRFs) or 3D Gaussian Splatting (3DGS). 
These formats exhibit a different trade-off between memory footprint and rendering speed: NeRFs are memory-efficient but slow to render, whereas 3DGS enable fast rendering at a substantially higher memory cost.
Existing encoders can process only one format, i.e., a model trained on NeRF weights does not read Gaussian primitives, and vice versa.
Yet, the two formats can be trained on the same rendered views of an object. Thus, they differ in the representation used to model the object, not in the object they encode.
\model{} is an encoder that maps both formats into a common embedding space, aligned across formats by a contrastive objective, and with a shared decoder enforcing the object's field reconstruction. 
In this space, the format of the input no longer matters: in classification, part segmentation, and language tasks, a head trained on one format transfers to the other one, with little to no performance degradation.
\model{} remains competitive with format-specific encoders in all tasks.
In addition, it enables retrieval from a unified gallery containing both formats, a task that no format-specific encoder can do, and retrieves the correct object at $88$--$90$\% recall@1, $14$--$18$~points above a CLIP baseline processing rendered views.
\end{abstract}
\begin{figure}[h]
  \centering
  \includegraphics[width=0.96\linewidth]{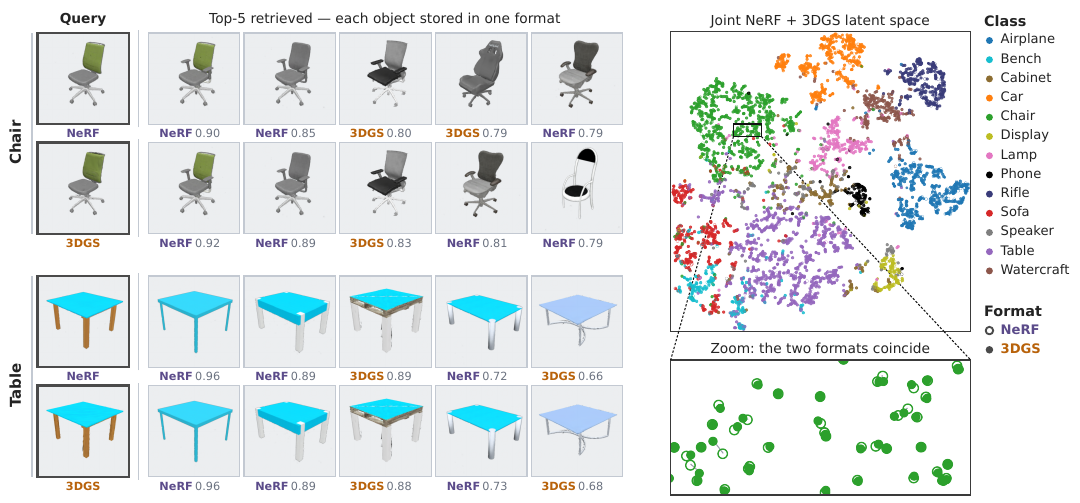}
  \caption{\textbf{\model{} organizes its embedding space by object and class, not by format.}
\textit{Left:} 
top-5 retrievals for two query objects, each queried from both its NeRF and its 3DGS. The gallery is mixed, with each object represented as either a NeRF or a 3DGS. 
Changing the query format leaves the retrieval results substantially unchanged. The retrieved neighbors span both formats, and their ranking depends on the similarity to the query object in terms of geometry and appearance rather than on the representation format.
\textit{Right:} t-SNE of \model{} embeddings for the ShapeNet test split. 
Classes form distinct clusters, where the two representation formats are interleaved. The zoom shows how the two representations of the same object map to virtually the same point.%
}
\label{fig:teaser}
\end{figure}

\section{Introduction}
Radiance fields have become a popular data modality: they are collected into large datasets and directly processed by deep learning models~\citep{amaduzzi2024llana, amaduzzi2025objanerf, shapesplat, xie2025unigs}.
A radiance field describes an object as a function assigning to each 3D point in space a density and a color.
Rendering an image means integrating this function along the rays of a camera, so one field replaces the images used to fit it.

A radiance field is usually stored in two different formats. A Neural Radiance Field (NeRF)~\citep{nerf} stores the function in the weights of a neural network. This field is continuous, can be queried at any point in space, and fits in a few megabytes of weights. 
Its compact representation, however, comes at the cost of slow rendering: evaluating the network along the rays of a camera is computationally expensive. 3D Gaussian Splatting (3DGS)~\citep{3dgs}, instead, stores the field as a set of anisotropic Gaussian primitives, each with a position, a covariance, an opacity, and spherical harmonic coefficients. The explicit spatial representation enables fast rendering, but requires storing a potentially large number of primitives, resulting in a substantially larger memory footprint. Thus, the two formats establish a different trade-off between memory efficiency and rendering speed.
In addition, encoding these formats presents distinct challenges. In NeRFs, the geometric structure of the object is entangled within the weights of the network, therefore lacking spatial grounding; in 3DGS, instead, every primitive is grounded in a specific point in space. What 3DGS lacks is continuity and structure: the primitives form an unordered, discrete set with no encoded relation between neighbors~\citep{nerfgs}.

These formats can be processed in several ways. One option is to render images and feed them to vision models. This method involves the choice of the rendering viewpoints and computationally expensive rendering pipelines. On the other hand, a recent line of work proposes to process the field directly, training encoders that ingest NeRF
weights~\citep{nf2vec} or sets of Gaussians~\citep{shapesplat, xie2025unigs}, to produce latents that support downstream tasks. %
Each of these encoders is designed with one single format in mind.
NeRF encoders consume weight matrices, while 3DGS encoders process point sets.
This discrepancy has two consequences.
The first is duplication.
No pretrained encoder transfers between the two formats.
Therefore, datasets gathered for NeRFs cannot supervise 3DGS models, and vice versa.
The second is that the representation determines the entire processing pipeline: an object represented as a NeRF and the same object represented as 3DGS must be encoded by different architectures, despite both describing the same underlying field.

As a NeRF and a 3DGS are \underline{two parameterizations of the same field}, we believe that an encoder should process each format, regardless of its parameterization.

We build \model{} on this principle.
Each format is processed by its own encoder branch, and both branches contribute to a single embedding shaped by two objectives: a contrastive loss aligns the two formats, and a shared radiance decoder reconstructs the original field from the embedding.
\model{} is trained on our dataset of paired NeRFs and 3DGS, optimized from the same rendered views of $300$k objects from ShapeNet~\citep{chang2015shapenet} and Objaverse~\citep{deitke2023objaverse}.
In the resulting space, the input format is no longer a constraint (\Cref{fig:teaser}, Right): task heads trained on NeRFs or 3DGS alone perform classification, part segmentation, captioning, and QA on both formats. Moreover, \model{} unlocks cross-format retrieval from mixed galleries containing objects represented either as NeRF or 3DGS (\Cref{fig:teaser}, Left).

We summarize our \textbf{contributions} as follows:
\begin{itemize}[itemsep=2pt, leftmargin=*]
\item \model{}, a single architecture that maps NeRFs and 3DGS into one shared embedding space.
\item Evidence that this space is format-agnostic: a classifier, a segmentation model, and a language assistant trained on one format transfer to the other, with little to no performance degradation.
\item Cross-format retrieval on mixed galleries, where \model{} reaches $88$--$90$\% recall@1, $14$--$18$~points above a rendering-based contrastive baseline, without its rendering cost and viewpoint selection.
\item The first paired dataset of NeRFs and 3DGS, with both representations fitted to the same rendered views of $300$k objects from ShapeNet and Objaverse.
\end{itemize}
\section{Related Work}
\textbf{Encoders for Neural Radiance Fields.}
A NeRF~\citep{nerf} represents an object as a radiance field parameterized by the weights of a neural network.
nf2vec~\citep{nf2vec} is the first encoder to directly process the weights of this MLP: it stacks the weights and biases into a matrix, processes each row with a shared MLP, and max-pools the rows into a global embedding that supports downstream tasks.
Later work connects this embedding to language.
LLaNA~\citep{amaduzzi2024llana} projects the output of nf2vec into the embedding space of a large language model, which answers questions and generates descriptions directly from NeRF weights. Spatial LLaNA~\citep{amaduzzi2026spatially} encodes the same tokens into a sequence arranged on a tri-plane, to provide localized features for reasoning about object details and spatial relations.
NeRFs can be stored in different network architectures, such as MLPs, tri-planes, and hash tables. \citet{ballerini2026weight} address this with a graph meta-network that encodes NeRFs of thirteen architectures. %
However, all thirteen are collections of weights. A NeRF and a set of Gaussians share no such structure, so a unified encoder for both remains an open question.

\textbf{Encoders for 3D Gaussian Splatting.} 
3DGS~\citep{3dgs} stores the radiance field as an unordered set of primitives, which connects this format to point-cloud processing~\citep{qi2017pointnet,qi2017pointnet++,zhao2021point,yu2022point}.
A primitive, however, carries spatial extent and appearance in addition to its position, which motivates encoders that read the full set of attributes.
ShapeSplat~\citep{shapesplat} pretrains a masked autoencoder over the primitives to perform object recognition.
UniGS~\citep{xie2025unigs} instead aligns the 3DGS embedding with the CLIP embeddings of the object's renders and captions.
SceneSplat~\citep{li2025scenesplat} and Chorus~\citep{li2026chorus} extend language supervision to scenes, predicting a feature per Gaussian rather than one descriptor per object.
These encoders are the mirror image of the NeRF encoders above: a 3DGS encoder cannot process the weights of a NeRF, and a NeRF encoder cannot process a set of Gaussians.

\textbf{Combining NeRFs and 3D Gaussian Splats.} Reconstruction methods already exploit the two formats together. \citet{nerfgs} optimize a NeRF alongside a set of Gaussians for the same scene, and VDGS~\citep{vdgs} drives Gaussian appearance with a neural field. In both cases, each format supplies what the other lacks. These methods support our premise that the two formats describe the same field in complementary ways.
These methods produce a better radiance field, optimized per scene. \model{} moves in the opposite direction: instead of combining the two formats into one field, it learns a joint embedding from paired NeRF–3DGS data during training, and at inference either format produces that embedding on its own.

\textbf{Shared embedding spaces.}
Mapping heterogeneous inputs into one space with a per-input encoder and a contrastive objective is an established recipe.
CLIP~\citep{clip} aligns images and text to turn the text encoder into a zero-shot classifier for images; ULIP~\citep{xue2023ulip, xue2024ulip2} and OpenShape~\citep{liu2023openshape} add a 3D encoder to a frozen image-text space; ImageBind~\citep{girdhar2023imagebind} trains every encoder against images alone and finds that encoders never trained together are aligned at test time.
These works showed that a shared space transfers across inputs. 
The inputs they align, however, carry different information: an image and its caption correspond without being equivalent, so a residual separation between their encoders is expected.
This modality gap is measurable and persistent, leaving a systematic offset between contrastively aligned encoders~\citep{modalitygap}. This gap degrades retrieval as soon as a single gallery mixes items of both kinds~\citep{closingmodality}.
The same effect appears when both formats are rendered and embedded with CLIP (\Cref{tab:retrieval}).
A NeRF and a set of Gaussians fitted to the same views, instead, are two fits to the same evidence, so a head trained on one branch should apply to the other without correction.

\section{Method}

In \model{}, each input format is processed by an encoder that produces a set of tokens. An Attentive Pooler aggregates each set into a single embedding $\bm{e} \in \mathbb{R}^{D}$. A decoder, shared by both branches, reconstructs the density and color field of the object from each of the embeddings. After training, the decoder is discarded, leaving two encoders that map both formats into a common space.

This embedding space has to satisfy two requirements.
It has to be \emph{shared}: the two encodings of an object must land on the same point, so that a model trained on one format can generalize to the other.
It also has to be \emph{expressive}: the embedding must retain the full nature of the input object, to unlock fine-grained downstream tasks.
An alignment objective on the two embeddings makes the space shared, and the reconstruction through the shared decoder makes it expressive.

\subsection{Radiance Field}
\label{sec:method:field}
A radiance field represents an object $o$ as a function of a 3D coordinate $\mathbf{x}$ of a point in space:
\begin{equation}
f_o : \mathbb{R}^3 \rightarrow \mathbb{R}^3 \times \mathbb{R}_{\geq 0},
\qquad
\mathbf{x} \mapsto \big( \mathbf{c}(\mathbf{x}),\; \sigma(\mathbf{x}) \big),
\label{eq:field}
\end{equation}
where $\sigma(\mathbf{x})$ is the density at $\mathbf{x}$ and
$\mathbf{c}(\mathbf{x})$ the color emitted there.
Volumetric rendering integrates $f_o$ along the rays of a camera, so a set of posed images of $o$ determines $f_o$ at every point of the space.
The NeRFs we encode share the architecture of nf2vec~\citep{nf2vec}: an MLP with three hidden layers of $64$ units.
Every 3DGS of our dataset keeps the zeroth-order spherical harmonic of each primitive, so \Cref{eq:field} describes both formats exactly.

\begin{figure}[h]
  \centering
  \includegraphics[width=0.97\linewidth]{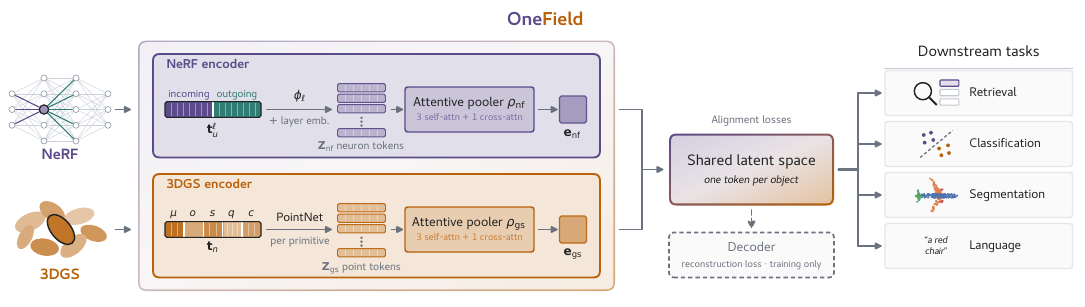}
  \caption{\textbf{\model{}:} Format-specific encoders map the NeRF and the 3DGS of an object to a single token in a shared latent space, where alignment losses pull the two formats together. The decoder is trained with a reconstruction loss and discarded during inference. The embeddings can then be used for downstream tasks in a format-agnostic scenario.}
  \label{fig:architecture}
\end{figure}

\subsection{NeRF Encoder: one token per neuron}
\label{sec:nerf_encoder}
As~\Cref{fig:architecture} (top left) shows, the NeRF encoder of \model{} takes as input the weights of a NeRF MLP. As in~\cite{nf2vec}, we concatenate the $L=4$ bias-free weight matrices $\mathbf{W}_l \in \mathbb{R}^{n_l \times n_{l-1}}$ of the NeRF MLP, where $n_i$ is the number of neurons in the $i$-th layer.
\citet{nf2vec} reshape this vector into rows of a fixed width and embed each row independently. However, in this way, one row will mix weights that belong to different neurons. To avoid this artifact, we tokenize the weights by neuron. The token of neuron $u$ in layer $l$ will be associated with the row of its input weights and the column of its output weights:
\begin{equation}
\mathbf{t}^{(l)}_u \;=\;
\big[\, \mathbf{W}_l[u,:] \;\;;\;\; \mathbf{W}_{l+1}[:,u] \,\big]
\;\in\; \mathbb{R}^{\,n_{l-1}+n_{l+1}} ,
\label{eq:token}
\end{equation}
with the second block empty for the output layer.
This tokenization has two advantages.
First, as each token corresponds to a neuron, the linear layers of the NeRF encoder will compute over a genuine structure of the MLP, rather than over slices of weights, which are artifacts of tokenization.
Second, the number of output tokens $T = \sum_l n_l = 208$ is fixed by the architecture of the NeRF rather than by a chosen row width.

Once stacked, each layer of the NeRF MLP will form a sequence of tokens. Each sequence is processed by a 3-layer MLP $\phi_\ell : \mathbb{R}^{n_{l-1}+n_{l+1}} \rightarrow \mathbb{R}^{512}
\rightarrow \mathbb{R}^{D}$. 
In addition, differently from~\cite{nf2vec}, we sum a learnable embedding, $\mathbf{p}_l \in \mathbb{R}^{D}$, which encodes the layer a token comes from:
\begin{equation}
\mathbf{z}^{(l)}_u \;=\; \phi_\ell\big(\mathbf{t}^{(l)}_u\big) + \mathbf{p}_l .
\label{eq:nerf_proj}
\end{equation}
Layer normalization over all units produces the full token set of the NeRF branch,
$\mathbf{Z}_{\mathrm{nf}} \in \mathbb{R}^{T \times D}$.

Finally, the sequence of tokens is aggregated into a single embedding $\bm{e}_{\mathrm{nf}}$ by an Attentive
Pooler~\citep{assran2025v}: three self-attention
blocks followed by a cross-attention block, where a single learnable query %
acts as $\bm{Q}$ and the neuron tokens as $\bm{K}$ and
$\bm{V}$.
\begin{equation}
\mathbf{e}_{\mathrm{nf}} \;=\; \rho_{\mathrm{nf}}\big(\mathbf{Z}_{\mathrm{nf}}\big)
\;\in\; \mathbb{R}^{D} , \qquad D = 1024
\label{eq:pool_nf}
\end{equation}
The information entangled within the weights of the NeRF is embedded into a single vector of dimension $D$.

\subsection{3DGS encoder: one token per Gaussian primitive}
\label{sec:gs_encoder}

A 3D Gaussian Splat is an explicit, unordered set of primitives, and each primitive is a self-contained description of one region of the object. We therefore treat the primitive as the unit of tokenization. %

A Gaussian $g_n$ is stored as a position $\boldsymbol{\mu}_n\in\mathbb{R}^3$, an opacity logit $o_n\in\mathbb{R}$, a log-scale $\mathbf{s}_n\in\mathbb{R}^3$, an unnormalized rotation quaternion $\mathbf{q}_n\in\mathbb{R}^4$, and $48$ spherical-harmonic coefficients $\mathbf{F}_n\in\mathbb{R}^{3\times16}$ for color. 
We pre-process these primitives as follows. First, we apply the activations used at rendering time, so that the token carries the opacity and the scale the renderer would actually use. Second, we keep only the zeroth-order harmonic, $\mathbf{c}_n = C_0\,\mathbf{F}^{\mathrm{dc}}_n + \tfrac{1}{2}$ with $C_0 = 1/(2\sqrt{\pi})$, and drop the remaining $45$ coefficients: they carry view-dependent appearance, which the field of~\Cref{eq:field} does not model. Third, we canonicalize the quaternion to a positive real part, since $\mathbf{q}$ and $-\mathbf{q}$ denote the same rotation. Thus, a primitive becomes the token:
\begin{equation}
\mathbf{g}_n =
\Big[\, \boldsymbol{\mu}_n \;;\; \mathrm{sigmoid}(o_n) \;;\;
\exp(\mathbf{s}_n) \;;\;
\mathbf{q}_n / \lVert \mathbf{q}_n \rVert \;;\; \mathbf{c}_n \,\Big]
\in \mathbb{R}^{14} .
\label{eq:gaussian}
\end{equation}
As shown in~\Cref{fig:architecture} (bottom left), the tokens are projected to $\mathbb{R}^{D}$ by a PointNet-style encoder~\citep{qi2017pointnet}, a five-layer MLP with batch normalization and ReLU. 
As $\phi_\ell$ on the NeRF side, it is applied to one primitive at a time with weights shared across primitives, 
and produces a set of tokens $\bm{Z}_{\mathrm{gs}}\in\mathbb{R}^{\,N\times D}$,
where $N$ is the number of primitives.
Appendix~\ref{app:splat_points} details how we handle the variable number of primitives in 3DGS.

A second Attentive Pooler $\rho_{\mathrm{gs}}$, identical in architecture to $\rho_{\mathrm{nf}}$ but with its own weights, collapses the set into one vector, $\mathbf{e}_{\mathrm{gs}} = \rho_{\mathrm{gs}}(\bm{Z}_{\mathrm{gs}}) \in \mathbb{R}^{D}$.

\subsection{Decoder}
\label{sec:decoder}
As shown in~\Cref{fig:architecture} (right), both encoders feed a single implicit decoder, adopted from nf2vec~\citep{nf2vec}. The decoder receives one embedding at a time, either $\bm{e}_{\mathrm{nf}}$ from the NeRF encoder or $\bm{e}_{\mathrm{gs}}$ from the 3DGS encoder, concatenated with a frequency encoding of a query point $\bm{x}\in\mathbb{R}^3$, and returns the color and volume density of the field at that point, $\mathrm{dec}(\bm{e},\bm{x})=(\bm{c},\sigma)$. The decoder is an MLP composed of linear layers and ReLUs.
Because the same decoder must reconstruct the field from either embedding, with no indication of which encoder produced it, both encoders are pushed to encode the field in the same way, regardless of the input format.

\subsection{Training and losses}
\label{sec:losses}
\model{} is trained end-to-end with three complementary losses that constrain the shared space. The embedding losses encourage the two formats of each object to align, while the rendering loss ensures that each embedding retains enough information to reconstruct the object through the decoder.

The embedding losses require every training object to be available in both formats, so that its NeRF and its 3DGS form a positive pair.
Matched pairs are pulled together by the SigLIP loss $\mathcal{L}_{\mathrm{siglip}}$~\citep{zhai2023sigmoid}. 
The similarity of the two $\ell_2$-normalized embeddings, rescaled by a learned temperature and bias, is pushed up when they come from the same object and down otherwise. 

Alignment alone does not prevent the two formats from settling into separate regions of the space, nor does it prevent the embeddings from occupying a low-dimensional subspace within it.
We therefore add a cross-format VICReg term~\citep{bardes2022vicreg}, $\mathcal{L}_{\mathrm{vic}}$, that combines an invariance term that pulls matched pairs together, a variance term that prevents dimensions from collapsing, and a covariance term that decorrelates dimensions.

The rendering supervision follows nf2vec~\citep{nf2vec}. For each object, we sample pixels from the views used for fitting, render them through the decoder conditioned on each of the object's embeddings, and compare the resulting colors against those rendered by the object's NeRF using a smooth $L_1$ loss. We apply the loss to both embeddings against the same target and average the two terms.

The training objective is a weighted sum of the loss terms described above. 
Encoders, attentive poolers, decoder, and SigLIP parameters are optimized end-to-end. Additional implementation details and the full loss formulations are provided in Appendix~\ref{app:implementationdetails} and Appendix~\ref{app:losses}, respectively.

\section{Experiments}

\subsection{Dataset}
\label{sec:dataset}
We train and validate \model{} on our proposed dataset, which contains paired NeRFs and 3DGS of objects from ShapeNet~\citep{chang2015shapenet} and Objaverse~\citep{deitke2023objaverse}.
The NeRFs belong to the dataset released   by~\citet{amaduzzi2025objanerf}, whereas we fit the 3DGS from the same views, so that the two formats of an object carry the same evidence and differ only in the parameterization.
Appendix~\ref{app:dataset_filtering} describes in detail the fitting of the 3DGS.
The dataset contains $294{,}084$ objects for training, $4{,}675$ for validation and $3{,}958$ for testing. 

\subsection{Baselines and Tasks}
\label{sec:baselines}
To the best of our knowledge, no encoder supports both NeRFs and 3DGS, so we compare \model{} against format-specific architectures: nf2vec~\citep{nf2vec} for NeRFs,  ShapeSplat-GMAE~\citep{shapesplat} and UniGS~\citep{xie2025unigs} for 3DGS.
UniGS additionally aligns 3DGS embeddings to CLIP, and thus uses 3DGS, images, and textual descriptions, whereas \model{}, ShapeSplat-GMAE, and nf2vec use only the radiance field parameters as input. %
We selected these encoders for their focus on object-centric representations and tasks. For a fair comparison, we train all baselines from scratch on our dataset using their released code, architecture, and training recipe. To provide the additional supervision required by UniGS, we use images and textual descriptions from  ShapeNeRF-Text~\citep{amaduzzi2024llana} and ObjaNeRF-Text~\citep{amaduzzi2025objanerf}. 
To compare the different models,  we address classification, retrieval, and part segmentation, as well as language tasks such as captioning and QA. Additional details on the MLP heads used for the downstream tasks are provided in Appendix~\ref{app:heads}.

\subsection{Classification}
\label{sec:classification}

\begin{wraptable}[12]{h}{0.50\textwidth}
\vspace{-20pt}
\centering
\small
\setlength{\tabcolsep}{3pt}
\caption{\textbf{A classifier trained on one format keeps its accuracy on the other.}
Accuracy in \% over the objects of ShapeNet test split; bold marks the best result per column.}
\label{tab:classification}

\resizebox{\linewidth}{!}{%
\begin{tabular}{lccc}
\toprule
\multirow{2}{*}{Method} & \multirow{2}{*}{Head trained on}
  & \multicolumn{2}{c}{Accuracy} \\
\cmidrule(lr){3-4}
& & NeRF & 3DGS \\
\midrule
nf2vec          & NeRF & 91.64          & \textemdash     \\
ShapeSplat-GMAE & 3DGS & \textemdash    & 91.03           \\
UniGS           & 3DGS & \textemdash    & \textbf{95.38}  \\
\model{}        & NeRF & \textbf{93.56} & 93.48           \\
\model{}        & 3DGS & \textbf{93.56} & 93.66           \\
\bottomrule
\end{tabular}%
}
\end{wraptable}

\Cref{tab:classification} reports classification accuracy on the $13$-class ShapeNet test split, containing $3{,}958$ objects.
To perform the task, we freeze each encoder and train an MLP head on embeddings from one format. 
\model{} is tested on both formats, thereby evaluating whether object categories remain legible across formats in the shared space. Format-specific encoders can only be evaluated on the format they were trained for. 
Thus, the empty cells are not omitted runs: nf2vec takes NeRFs, while ShapeSplat-GMAE and UniGS take only 3DGS, so neither admits off-diagonal evaluation. \model{} is the only encoder for which all four train/test pairs are defined. 
A head trained on \model{}'s NeRF embeddings loses only $0.08$ accuracy points when tested on 3DGS, while one trained on 3DGS loses $0.10$ points when tested  on NeRFs, showing that the two formats are effectively interchangeable for downstream classification.
On their native formats, \model{} outperforms both single-format encoders: $93.56$ vs.~$91.64$ for nf2vec on NeRFs, and $93.66$ vs.~$91.03$ for ShapeSplat-GMAE on 3DGS. UniGS, which, unlike \model{} and ShapeSplat-GMAE, draws additional supervision from textual captions and rendered images, achieves the highest accuracy on 3DGS ($95.38$). 
Overall, the experiments demonstrate that \model{} provides a shared, format-agnostic embedding space that enables effective classification across both representation formats.

\subsection{Retrieval}
\label{sec:retrieval}

The retrieval experiments reported in this subsection quantitatively assess whether the embedding space is format-biased or instead captures global geometry and appearance across representations.

Given a NeRF or 3DGS query, we retrieve its counterpart in the other format by cosine similarity. A query is a hit at rank $K$ if its counterpart is among the $K$ nearest items. We report recall@$K$ over the $3{,}958$ objects of the ShapeNet test split in~\Cref{tab:retrieval}.
Specifically, for each query object, represented as a NeRF or 3DGS, we consider galleries that include the same object represented in the other format (i.e., 3DGS or NeRF), along with all other objects represented either in the other format or in both (\Cref{tab:retrieval}, Other-format and Mixed galleries, respectively). The mixed gallery is the hardest setting: each query is compared with $7{,}915$ items and the correct match must outrank the $3{,}957$ same-format objects, exposing whether the embedding is organized by object identity or by format.

\begin{wrapfigure}[16]{r}{0.50\textwidth}
    \vspace{-15pt}
  \centering
  \includegraphics[width=0.50\textwidth]{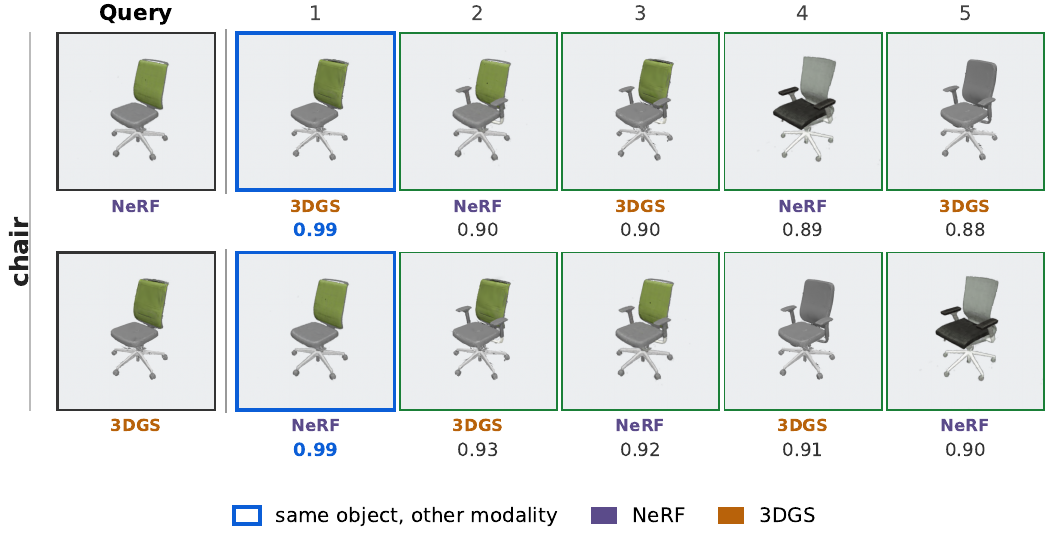}
  \caption{\textbf{Retrieval against a mixed gallery.} The chair is queried from its NeRF and 3DGS embeddings against a gallery holding both formats, tiles ordered by cosine similarity. The top match is always the same object in the other format, clearly separated from the rest.} %
  \label{fig:retrieval}
\end{wrapfigure}

Since format-specific encoders cannot perform cross-format retrieval, we use CLIP as a baseline. Each object is rendered from $36$ views, encoded with pre-trained ViT-L/14~\citep{clip}, and mean-pooled across views.

In the Other-format gallery, \model{} reaches $92.29$ and $91.61$ R@1 for NeRF and 3DGS queries, respectively, outperforming the baseline by $5.88$ and $2.78$ points; R@10 exceeds $99.40$ in both directions. Mixing the formats leaves these numbers almost unchanged: in the mixed gallery, R@1 drops by only $2.60$ and $3.74$ points, whereas the baseline drops by $14.86$ and $14.75$ points.
The CLIP baseline is partly organized by format-specific rendering signatures, causing same-format distractors to outrank the true match. \model{} learns to suppress these signatures, which is particularly evident in the mixed gallery.

\Cref{fig:retrieval} shows an exemplar ranking: the nearest neighbor is the query's counterpart, followed by objects similar in shape and appearance, with NeRFs and 3DGS alternating throughout the ranking. Additional examples are reported in Appendix~\ref{app:retrieval_qualitative}.

\begin{table}[t]
\small
\centering
\setlength{\tabcolsep}{3pt}

\caption{\textbf{\model{} retrieves an object across formats, and mixing the two
formats in one gallery costs it $3$ points instead of $15$.}
Given an object encoded from one format as query (rows), we retrieve the same object
stored in the other format, from a gallery holding only the other format
(\textit{left}) or both formats (\textit{right}).
Recall@$K$ in \%, on the $3{,}958$ objects of the ShapeNet test split.
}
\label{tab:retrieval}

\begin{tabular*}{\textwidth}{@{\extracolsep{\fill}}lcccccccccccc@{}}
\toprule
& \multicolumn{6}{c}{Other-format gallery} & \multicolumn{6}{c}{Mixed gallery} \\
\cmidrule(lr){2-7} \cmidrule(lr){8-13}
& \multicolumn{3}{c}{NeRF query} & \multicolumn{3}{c}{3DGS query}
& \multicolumn{3}{c}{NeRF query} & \multicolumn{3}{c}{3DGS query} \\
\cmidrule(lr){2-4} \cmidrule(lr){5-7} \cmidrule(lr){8-10} \cmidrule(lr){11-13}
Method & R@1 & R@5 & R@10 & R@1 & R@5 & R@10 & R@1 & R@5 & R@10 & R@1 & R@5 & R@10 \\
\midrule
CLIP  & 86.41 & 93.99 & 95.76 & 88.83 & 96.21 & 97.55 & 71.55 & 85.88 & 90.47 & 74.08 & 88.50 & 92.55 \\
\model{} & \textbf{92.29} & \textbf{99.19} & \textbf{99.72} & \textbf{91.61} & \textbf{98.76} & \textbf{99.44} & \textbf{89.69} & \textbf{98.08} & \textbf{99.19} & \textbf{87.87} & \textbf{97.60} & \textbf{98.76} \\
\bottomrule
\end{tabular*}
\end{table}

\subsection{Segmentation}
\label{sec:segmentation}
Unlike classification and retrieval, part segmentation tests whether the embedding preserves local part identity and spatial structure. Given an object embedding and a point coordinate, a two-hidden-layer, category-specific head predicts the part assigned to that point. As in~\Cref{sec:classification}, each head is trained on one format and evaluated on both, where possible.

\Cref{tab:segmentation} reports per-category mIoU on the five ShapeNetPart categories. \model{} is most accurate in every column except ``Car'' on 3DGS, where ShapeSplat-GMAE reaches $66.01$ versus $62.62$.
UniGS has the lowest overall score ($67.70$).

\begin{table}[h]
\centering
\caption{\textbf{A part segmentation head trained on one format transfers to the other within $0.92$ mIoU.}
Given the global embedding of an object and the coordinates of a point, a per-category head predicts the part the point belongs to.
We report mIoU in \% on the ShapeNetPart test split;
bold marks the best result per column.}
\label{tab:segmentation}
\resizebox{\textwidth}{!}{%
\begin{tabular}{llcccccccccccc}
\toprule
\multirow{2}{*}{Method} & \multirow{2}{*}{Head trained on} & \multicolumn{2}{c}{Airplane} & \multicolumn{2}{c}{Car} & \multicolumn{2}{c}{Chair} & \multicolumn{2}{c}{Lamp} & \multicolumn{2}{c}{Table} & \multicolumn{2}{c}{Mean} \\
\cmidrule(lr){3-4} \cmidrule(lr){5-6} \cmidrule(lr){7-8} \cmidrule(lr){9-10} \cmidrule(lr){11-12} \cmidrule(lr){13-14}
 & & NeRF & 3DGS & NeRF & 3DGS & NeRF & 3DGS & NeRF & 3DGS & NeRF & 3DGS & NeRF & 3DGS \\
\midrule
nf2vec           & NeRF  & 71.38 & \textemdash{}     & 60.88          & \textemdash{}     & 82.62 & \textemdash{}     & 69.04 & \textemdash{}     & 75.25 & \textemdash{}     & 71.83 & \textemdash{}     \\
ShapeSplat-GMAE  & 3DGS  & \textemdash{}     & 74.02 & \textemdash{}     & \textbf{66.01} & \textemdash{}     & 81.51 & \textemdash{}     & 71.02 & \textemdash{}     & 76.13 & \textemdash{}     & 73.74 \\
UniGS            & 3DGS  & \textemdash{}     & 75.87 & \textemdash{}     & 23.95          & \textemdash{}     & 84.98 & \textemdash{}     & 74.42          & \textemdash{}     & 79.29 & \textemdash{}     & 67.70 \\
\model{}             & NeRF  & \textbf{76.95} & 77.11 & \textbf{62.00} & 62.07 & \textbf{86.82} & 87.11 & 74.45 & 74.50 & \textbf{79.16} & \textbf{79.30} & \textbf{75.88} & 76.02 \\
\model{}             & 3DGS  & 76.39 & \textbf{77.31} & 61.85 & 62.62 & 86.64 & \textbf{87.41} & \textbf{74.72} & \textbf{74.90} & 78.74 & 79.04 & 75.67 & \textbf{76.26} \\
\bottomrule
\end{tabular}%
}
\end{table}

Cross-format transfer is also strong: the NeRF- and 3DGS-trained heads differ by at most $0.92$ mIoU on any category and $0.60$ on the category mean, across both evaluation formats. This is a more challenging test than classification because the global embedding must retain information on individual objects' parts. 
In \model{}, the agreement is point-wise for both heads, i.e., the head for NeRFs assigns identical parts to $97.7$\% of points using 3DGS embeddings, and similar performance is achieved by the 3DGS head ($97.4$\%). 
\begin{wrapfigure}[10]{r}{0.48\textwidth}
    \vspace{-12pt}
    \centering
    \includegraphics[width=\linewidth]{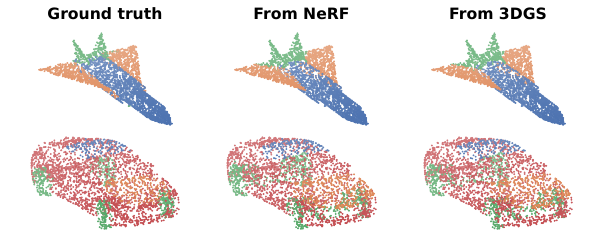}
    \caption{\textbf{The same head segments an object almost identically from its NeRF or 3DGS.}
    }
    \label{fig:segmentation}
\end{wrapfigure}
Read together with~\Cref{sec:classification} and~\Cref{sec:retrieval}, these results show that \model{} supports both global object recognition and local part prediction: unlike category, which is constant over an object, part identity varies across points and therefore requires spatial structure. \model{} preserves both across formats, allowing a head trained on one to be applied to the other.
\Cref{fig:segmentation} shows the predictions side by side.
Additional examples are in Appendix~\ref{app:segmentation_qualitative}.

\subsection{Captioning and QA}
\label{sec:language}
Our final evaluation assesses whether a single embedding can condition a language model for open-ended description and question answering. We follow the pipeline of~\citet{amaduzzi2024llana}, replacing their encoder nf2vec with \model{}. An MLP projector maps the frozen embedding into the token space of Llama-2-7B~\citep{touvron2023llama}, whose projected embedding is concatenated with the input prompt. We first train the projector alone, then jointly train the projector and language model, using the text annotations released by~\citet{amaduzzi2024llana,amaduzzi2025objanerf}. We evaluate brief and detailed captioning and QA. All baselines use the same pipeline, so the comparison isolates the representations. \Cref{tab:language_compact} reports sentence-level similarity using SBERT~\citep{sbert} and SimCSE~\citep{simcse}; additional NLP metrics are reported in Appendix~\ref{app:language_metrics}.

\begin{table}[h]
\centering
\small
\setlength{\tabcolsep}{5pt}

\caption{\textbf{A language model conditioned on \model{} embeddings describes either format equally well.}
Sentence-level similarity between generated and reference text, via cosine similarity of SBERT and SimCSE embeddings.
\model{} is the only encoder that can be evaluated on a format it was not trained on, and it remains competitive with format-specific encoders.}
\label{tab:language_compact}

\resizebox{0.94\textwidth}{!}{%
\begin{tabular}{lllcccccc}
\toprule
\multirow{2}{*}{Method} & \multirow{2}{*}{Projector trained on} & \multirow{2}{*}{Evaluated on} & \multicolumn{2}{c}{Brief description} & \multicolumn{2}{c}{Detailed description} & \multicolumn{2}{c}{Single-round QA} \\
\cmidrule(lr){4-5} \cmidrule(lr){6-7} \cmidrule(lr){8-9}
 & & & SBERT & SimCSE & SBERT & SimCSE & SBERT & SimCSE \\
\midrule
nf2vec          & NeRF & NeRF & 75.96          & 77.20          & 78.77          & 81.00          & 81.96          & 82.43          \\
\model{}        & NeRF & NeRF & 77.93          & 79.03          & 79.74          & 81.75          & 82.51          & 83.08          \\
\model{}        & NeRF & 3DGS & \textbf{77.96} & \textbf{79.14} & \textbf{79.84} & \textbf{81.94} & \textbf{82.53} & \textbf{83.13} \\
\midrule
ShapeSplat-GMAE & 3DGS & 3DGS & 76.09          & 77.11          & 78.45          & 80.37          & 82.48          & 82.98          \\
UniGS           & 3DGS & 3DGS & \textbf{80.62} & \textbf{81.62} & \textbf{82.16} & \textbf{84.16} & \textbf{82.96} & \textbf{83.49} \\
\model{}        & 3DGS & NeRF & 77.51          & 78.59          & 79.57          & 81.66          & 82.51          & 83.09          \\
\model{}        & 3DGS & 3DGS & 77.95          & 79.09          & 80.20          & 82.17          & 82.55          & 83.14          \\
\bottomrule
\end{tabular}%
}
\end{table}

\model{} outperforms nf2vec and ShapeSplat-GMAE on every task, both on their native and cross-format evaluations. UniGS is the only competitor ahead of \model{}.
However, UniGS uses language annotations when pre-training its 3DGS encoder and when training the projector and language model. Specifically, its encoder is pre-trained to align 3DGS embeddings with CLIP embeddings of the same textual annotations used here for language adaptation. Thus, UniGS receives language supervision in both stages, whereas \model{} and the other methods see language only during projector and language-model training. 
Despite this, \model{} remains within $2.67$ SBERT points from UniGS on brief description, $1.96$ on detailed description, and $0.41$ on QA.

Cross-format transfer also holds for language generation, including the longest and least constrained outputs. Training the projector and language model on NeRF embeddings and evaluating on 3DGS, or vice versa, produces a maximum gap of only $0.63$ SBERT points on detailed descriptions. Moreover, \model{} transfers across formats while outperforming specialists on their native formats: trained on NeRFs and tested on 3DGS, it reaches $77.96$ SBERT on brief descriptions versus $76.09$ for ShapeSplat-GMAE; trained on 3DGS and tested on NeRFs, it reaches $77.51$ versus $75.96$ for nf2vec on NeRFs. Thus, even when the language pipeline is trained on one format, \model{} can interpret the other without sacrificing performance relative to format-specific encoders.

\section{Ablation results}
\label{sec:ablations}

\subsection{Reconstruction objective}
\label{app:decoder_ablation}
The shared decoder reconstructs the radiance field from the embedding of either format, so the embedding must retain the information needed to rebuild the object, not only what aligns the two formats.
To measure its contribution, we retrain \model{} from scratch without the decoder and its reconstruction loss, so the model is trained with the alignment objective alone; everything else is unchanged.
We evaluate it with the same downstream protocols as the full model (Tables~\ref{tab:retrieval_decoder_ablation}, \ref{tab:classification_decoder_ablation} and~\ref{tab:segmentation_decoder_ablation}).
Removing the decoder lowers every metric of every task.
In cross-format retrieval, R@1 drops by $3.4$ and $2.9$ points with the other-format gallery (NeRF and 3DGS query), and by $4.8$ and $4.1$ points with the mixed gallery.
Classification accuracy drops by $1.8$ to $2.6$ points, and the mean part-segmentation mIoU by $2.2$ to $2.5$ points, up to $3.7$ on Chair.
The reconstruction objective therefore makes the shared embedding more informative for every downstream task.

\begin{table}[h]
\small
\setlength{\tabcolsep}{3pt}
\begin{minipage}[b]{0.61\textwidth}
\centering
\caption{\textbf{Decoder ablation: cross-format retrieval.} \model{} with and without the shared decoder and its reconstruction loss.}
\label{tab:retrieval_decoder_ablation}
\resizebox{\linewidth}{!}{%
\begin{tabular}{llcccccc}
\toprule
\multirow{2}{*}{Gallery} & \multirow{2}{*}{Method} & \multicolumn{3}{c}{NeRF query} & \multicolumn{3}{c}{3DGS query} \\
\cmidrule(lr){3-5} \cmidrule(lr){6-8}
& & R@1 & R@5 & R@10 & R@1 & R@5 & R@10 \\
\midrule
\multirow{2}{*}{Other-format} & with decoder & \textbf{92.29} & \textbf{99.19} & \textbf{99.72} & \textbf{91.61} & \textbf{98.76} & \textbf{99.44} \\
& w/o decoder & 88.93 & 98.48 & 99.29 & 88.73 & 98.28 & 99.07 \\
\midrule
\multirow{2}{*}{Mixed} & with decoder & \textbf{89.69} & \textbf{98.08} & \textbf{99.19} & \textbf{87.87} & \textbf{97.60} & \textbf{98.76} \\
& w/o decoder & 84.94 & 96.74 & 98.64 & 83.78 & 96.69 & 98.43 \\
\bottomrule
\end{tabular}%
}

\end{minipage}\hfill
\begin{minipage}[b]{0.36\textwidth}
\centering
\caption{\textbf{Decoder ablation: classification.} \model{} with and without the shared decoder and its reconstruction loss.}
\label{tab:classification_decoder_ablation}
\resizebox{\linewidth}{!}{%
\begin{tabular}{lccc}
\toprule
\multirow{2}{*}{Method} & \multirow{2}{*}{Head trained on}
  & \multicolumn{2}{c}{Accuracy} \\
\cmidrule(lr){3-4}
& & NeRF & 3DGS \\
\midrule
with decoder & NeRF & \textbf{93.56} & 93.48 \\
with decoder & 3DGS & \textbf{93.56} & \textbf{93.66} \\
\midrule
w/o decoder & NeRF & 91.08 & 91.71 \\
w/o decoder & 3DGS & 91.01 & 91.66 \\
\bottomrule
\end{tabular}%
}

\end{minipage}
\end{table}
\begin{table}[h]
\centering
\caption{\textbf{Decoder ablation: part segmentation.} \model{} with and without the shared decoder and its reconstruction loss.}
\label{tab:segmentation_decoder_ablation}
\resizebox{\textwidth}{!}{%
\begin{tabular}{llcccccccccccc}
\toprule
\multirow{2}{*}{Method} & \multirow{2}{*}{Head trained on} & \multicolumn{2}{c}{Airplane} & \multicolumn{2}{c}{Car} & \multicolumn{2}{c}{Chair} & \multicolumn{2}{c}{Lamp} & \multicolumn{2}{c}{Table} & \multicolumn{2}{c}{Mean} \\
\cmidrule(lr){3-4} \cmidrule(lr){5-6} \cmidrule(lr){7-8} \cmidrule(lr){9-10} \cmidrule(lr){11-12} \cmidrule(lr){13-14}
 & & NeRF & 3DGS & NeRF & 3DGS & NeRF & 3DGS & NeRF & 3DGS & NeRF & 3DGS & NeRF & 3DGS \\
\midrule
with decoder & NeRF & \textbf{76.95} & 77.11 & \textbf{62.00} & 62.07 & \textbf{86.82} & 87.11 & 74.45 & 74.50 & \textbf{79.16} & \textbf{79.30} & \textbf{75.88} & 76.02 \\
with decoder & 3DGS & 76.39 & \textbf{77.31} & 61.85 & \textbf{62.62} & 86.64 & \textbf{87.41} & \textbf{74.72} & \textbf{74.90} & 78.74 & 79.04 & 75.67 & \textbf{76.26} \\
\midrule
w/o decoder & NeRF & 75.07 & 75.53 & 59.69 & 59.83 & 83.17 & 83.77 & 73.57 & 73.71 & 76.60 & 76.38 & 73.62 & 73.84 \\
w/o decoder & 3DGS & 75.17 & 76.02 & 58.74 & 59.24 & 83.06 & 84.01 & 72.84 & 73.38 & 76.51 & 76.22 & 73.26 & 73.77 \\
\bottomrule
\end{tabular}%
}
\end{table}

\subsection{Alignment Objective}
The alignment objective of \model{} has two terms: a SigLIP contrastive loss and a cross-modal VICReg term. 
To verify that both are needed, we retrain \model{} with each term separately set to zero, keeping everything else fixed.

\textbf{Contrastive term.}
Without the contrastive term, VICReg has no mechanism to separate different objects: its alignment term acts on paired samples, while its variance and covariance terms operate independently of object identity. Alignment therefore remains intact, but neighborhoods become crowded, and R@$1$ on validation set drops from $92.5\%$ to $83.2\%$. The gap shrinks to $3.7$ points at $K=5$ and $2.3$ at $K=10$, indicating that correspondence is preserved but the margin needed to rank the counterpart first is lost. The two terms are therefore complementary.

\begin{wrapfigure}[14]{r}{0.38\columnwidth}
    \vspace{-0pt}
    \centering
    \includegraphics[width=0.90\linewidth]{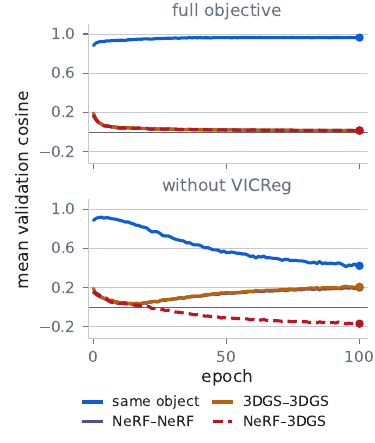}
    \caption{\textbf{VICReg ablation.}}
    \label{fig:ablation}
\end{wrapfigure}

\textbf{VICReg contribution.}
A ranking objective can be satisfied by multiple geometries, and without VICReg the model converges to two separate but aligned spaces. As~\Cref{fig:ablation} shows, the cosine similarity between the two embeddings of the same object decreases from $0.89$ to $0.42$, while random same-format pairs rise to $+0.20$ and random cross-format pairs fall to $-0.17$. Thus, the two formats cluster separately: a NeRF becomes closer to an unrelated NeRF than to an unrelated 3DGS, and its 3DGS counterpart is only $0.22$ farther than that unrelated NeRF, versus $0.95$ with the full objective.

An additional analysis on the robustness of \model{} to the views used for fitting the NeRFs and 3DGS is provided in Appendix~\ref{app:view_robustness}.

\section{Conclusion}
\label{sec:conclusion}
\label{sec:limitations}

The format in which a radiance field is stored is a property of the pipeline that produced it, not of the object it describes, and downstream models should not depend on it. Processing NeRFs and 3DGS separately leaves two disjoint lines of work, with encoders that do not transfer and datasets that cannot supervise one another. Radiance fields should instead be treated as a single kind of data, with encoders, datasets, and benchmarks built for the field rather than for its parameterization.

\model{} builds on this premise, proposing an encoder that learns a shared embedding space between these two formats. In this space, the format stops being a variable that downstream tasks must account for. A classification head trained on NeRFs can classify 3DGS. A segmentation head trained on NeRFs can label the points of a Gaussian splat, agreeing with itself on $97.7$\% of them. A language model conditioned on NeRF embeddings can describe objects it receives as Gaussian splats. A mixed NeRF-3DGS gallery returns the same object first, whichever format the query has. Throughout, \model{} remains competitive with format-specific encoders.

Two limitations point to future work. First, compressing a field into a single global vector keeps the shared space compact but may limit its expressiveness. Tasks that need finer localization, such as dense correspondence, open-vocabulary grounding, or multi-part reasoning, likely need more capacity than one token. Second, \model{} is trained and evaluated on object-centric data, whereas NeRFs and 3DGS are often fitted to scenes. A scene-level encoder must segment the field into objects, represent their spatial relations, and stay format-agnostic even though the two formats reconstruct backgrounds and unobserved regions differently.

\section*{Acknowledgement}
We acknowledge ISCRA for awarding this project access to the LEONARDO supercomputer, owned by the EuroHPC Joint Undertaking, hosted by CINECA (Italy) .

\bibliography{iclr2027_conference}
\bibliographystyle{iclr2027_conference}

\newpage

\appendix
\section{Appendix}

\subsection{Fitting 3DGS}
\label{app:dataset_filtering}
All the 3DGS presented in our dataset were fitted by us to match the NeRFs available in the dataset released by~\cite{amaduzzi2024llana,amaduzzi2025objanerf}. We fit the 3DGS on the same training views used for the NeRFs. Every object is fitted independently for $30{,}000$ steps using the photometric objective of~\cite{3dgs}: an L1 term, and a D-SSIM term weighted $0.8$ and $0.2$. The points of each 3DGS are initialized from $5{,}000$ points randomly sampled from the original mesh of the object, as in~\cite{shapesplat}.

\subsection{Robustness to splat resolution}
\label{app:splat_points}

The number of Gaussians an object is fitted with is a free parameter in our architecture, and one that the encoder does not control: objects holding more than $5{,}000$ splats are randomly subsampled to $5{,}000$ when they are loaded, and a batch is then formed at the smallest count among the objects it contains, $N = \min_b \min(M_b, 5{,}000)$, with every object being randomly subsampled to that size. Both subsamplings are drawn afresh each time an object is loaded, so an object above the batch size is seen with a different subset of its primitives at every epoch.

We therefore measure how much of the splat is needed for its embedding to still align with its NeRF counterpart. We take $500$ ShapeNet test objects that hold more than $5{,}000$ Gaussians, subsample each splat uniformly to a given number, re-encode it, and compare the result against the NeRF embedding
of the same object, which is left unchanged throughout.

\Cref{tab:point_count} reports the results considering a varying number of primitives. 
Alignment saturates well below the maximum resolution: at $512$ Gaussians the NeRF--3DGS similarity is already $98.6\%$ of the value obtained with the full $5{,}000$, and from $1{,}024$ on, five times fewer primitives than the cap, it is indistinguishable from it. 
The spread shrinks in the same way, from $0.256$ at $32$ Gaussians to $0.066$ from $1{,}024$ onward, so the agreement holds object by object and is not an average over a wide distribution. 
Only below roughly $128$ Gaussians, the splat embedding drifts away from its NeRF counterpart, which is also the point at which too few primitives can no longer adequately describe the object.

\begin{table}[h]
\centering
\small
\caption{\textbf{Cross-modal alignment against the number of Gaussians.} Each object's 3DGS is
subsampled to the given number of Gaussians and re-encoded, while its NeRF embedding is left
unchanged; we report the mean per-object cosine similarity between the two over $500$ ShapeNet test
objects that hold more than $5{,}000$ Gaussians. The curve saturates at roughly $1{,}024$ Gaussians,
five times fewer than the $5{,}000$ the encoder is trained with.}
\setlength{\tabcolsep}{4pt}
\begin{tabular}{lcccccccccc}
\toprule
Gaussians & $32$ & $64$ & $128$ & $256$ & $512$ & $1024$ & $2048$ & $3072$ & $4096$ & $5000$ \\
\midrule
Cosine sim. & 0.410 & 0.665 & 0.828 & 0.896 & 0.927 & 0.938 & 0.940 & 0.941 & 0.940 & 0.941 \\
Std         & 0.256 & 0.216 & 0.145 & 0.096 & 0.078 & 0.066 & 0.067 & 0.066 & 0.068 & 0.066 \\
\bottomrule
\end{tabular}

\label{tab:point_count}
\end{table}

\subsection{Implementation details}
\label{app:implementationdetails}
We train on $4$ nodes with $4$ NVIDIA A100 $64$\,GB each, $16$ GPUs in total. Every GPU holds $12$ objects, so one step covers $|\mathcal{B}|=192$ objects. The learning rate is set per GPU and scaled linearly with the number of GPUs, $10^{-6}$ each, and so $1.6\times10^{-5}$ in total. We optimize with AdamW for $200$ epochs of $1{,}531$ steps each. An epoch takes $24.6$ minutes, so the full training time is about $82$ hours or $1{,}312$ GPU-hours.

Gradients are averaged over the $16$ GPUs. The embeddings are gathered across them before computing the two loss terms, so that $\mathcal{L}_{\mathrm{siglip}}$ scores all $192^2$ pairs and the variance and covariance of $\mathcal{L}_{\mathrm{vic}}$ are estimated over $192$ objects instead of $12$; the gather is differentiable, so each gradient returns to the GPU that produced its embedding.

\subsection{Training objectives}
\label{app:losses}

\Cref{sec:losses} introduced the four terms of the training objective. Here we provide their full formulations. In the subsequent notation, $\mathcal{B}$ represents a batch of objects, $D$ the dimension of the embedding space, and
$\bm{e}_{\mathrm{nf},i}$ and $\bm{e}_{\mathrm{gs},i}$ the two embeddings of the $i$-th object.

\paragraph{Alignment.}
The SigLIP loss~\citep{zhai2023sigmoid} scores each of the $|\mathcal{B}|^2$
NeRF--3DGS pairs of a batch:
\begin{equation}
\mathcal{L}_{\mathrm{siglip}}
= -\frac{1}{|\mathcal{B}|}\sum_{i=1}^{|\mathcal{B}|}\sum_{j=1}^{|\mathcal{B}|}
\ln \frac{1}
{1 + e^{-z_{ij}\left(\tau\,\bm{e}_{\mathrm{nf},i}\cdot\bm{e}_{\mathrm{gs},j} + \beta\right)}},
\end{equation}
where $z_{ij}=+1$ if $i=j$ and $-1$ otherwise, $\tau$ and $\beta$ are learnable scalars. The two embeddings are $\ell_2$-normalized before the dot product.
Before computing the loss, the embeddings of all GPUs are gathered into a single batch of size $|\mathcal{B}|=192$.

We also employ a cross-format VICReg term~\citep{bardes2022vicreg} to prevent the two formats from settling into two separate regions of the space.
Let $\bm{E}_{\mathrm{nf}},\bm{E}_{\mathrm{gs}}\in\mathbb{R}^{|\mathcal{B}|\times D}$
be the stack of embeddings for a batch; VICReg combines an
invariance term $s$ that pulls matched pairs together, a variance term $v$ that
keeps every dimension from collapsing, and a covariance term $c$ that decorrelates dimensions:
\begin{align}
s(\bm{E},\bm{E}') &= \frac{1}{|\mathcal{B}|\,D}\sum_{i=1}^{|\mathcal{B}|}
\big\lVert\bm{e}_i-\bm{e}'_i\big\rVert_2^2, \\
v(\bm{E}) &= \frac{1}{D}\sum_{j=1}^{D}
\max\!\Big(0,\;\gamma-\underbrace{\sqrt{\mathrm{Var}(\bm{E}^{j})+\epsilon}}_{\text{standard deviation}}\Big), \\
c(\bm{E}) &= \frac{1}{D}\sum_{k\neq l}\big[\mathrm{Cov}(\bm{E})\big]_{k,l}^{2},
\end{align}
where $\bm{e}_i \in\mathbb{R}^{D}$ is the embedding of the $i$-th object, $\bm{E}^{j}$ is the $j$-th column of the embeddings' stack, and $\mathrm{Cov}(\bm{E})=\frac{1}{|\mathcal{B}|-1}\sum_{i}(\bm{e}_i-\bar{\bm{e}})
(\bm{e}_i-\bar{\bm{e}})^{\top}$ is the covariance matrix of the batch,
$\bar{\bm{e}}$ its mean, $\gamma=1$ the target standard deviation and $\epsilon$ a
small constant for numerical stability. 

Only the invariance term is cross-format;
variance and covariance are computed within each format:
\begin{equation}
\mathcal{L}_{\mathrm{vic}} = \lambda_{s}\,s(\bm{E}_{\mathrm{nf}},\bm{E}_{\mathrm{gs}})
+ \frac{\lambda_{v}}{2}\big[v(\bm{E}_{\mathrm{nf}})+v(\bm{E}_{\mathrm{gs}})\big]
+ \frac{\lambda_{c}}{2}\big[c(\bm{E}_{\mathrm{nf}})+c(\bm{E}_{\mathrm{gs}})\big],
\end{equation}
with $(\lambda_s,\lambda_v,\lambda_c)=(25,25,1)$ as in~\cite{bardes2022vicreg}.

\paragraph{Reconstruction.}
Let $\mathcal{I}$ be
the set of views an object was fitted on and $\mathcal{S}(I)$ a subset of pixels
sampled from view $I\in\mathcal{I}$. For a pixel $\bm{p}$, let
$C_{\mathcal{N}}(\bm{p})$ be the color rendered by the object's own NeRF and
$C_{\mathrm{D}}(\bm{e},\bm{p})$ the color rendered by the decoder conditioned on an
embedding $\bm{e}$ of that object. 
The rendering loss of that embedding is: 
\begin{equation}
\mathcal{L}_{\mathrm{R}}(\bm{e}) = \sum_{I\in\mathcal{I}}\ \sum_{\bm{p}\in\mathcal{S}(I)}
\mathrm{smoothL1}\big(C_{\mathcal{N}}(\bm{p}),\,C_{\mathrm{D}}(\bm{e},\bm{p})\big).
\end{equation}
As in~\cite{nf2vec}, this loss is computed twice: $\mathcal{L}^{\mathrm{fg}}_{\mathrm{R}}$ on foreground pixels, and $\mathcal{L}^{\mathrm{bg}}_{\mathrm{R}}$ on points sampled from cells the occupancy grid marks as empty, whose target is the background color. The latter is what tells the decoder where the object is \emph{not}, since the rays of the former only ever sample occupied cells.

We apply these two reconstruction losses to both embeddings of the object and average the two, so that $\bm{e}_{\mathrm{nf}}$ and $\bm{e}_{\mathrm{gs}}$ are supervised against the same target.

\paragraph{Full training objective.}The loss terms detailed above are combined as follows:
\begin{equation}
\mathcal{L} = w_{\mathrm{fg}}\,\mathcal{L}^{\mathrm{fg}}_{\mathrm{R}}
+ w_{\mathrm{bg}}\,\mathcal{L}^{\mathrm{bg}}_{\mathrm{R}}
+ w_{\mathrm{c}}\,\mathcal{L}_{\mathrm{siglip}}
+ w_{\mathrm{v}}\,\mathcal{L}_{\mathrm{vic}},
\end{equation}
with $w_{\mathrm{fg}}=0.8$, $w_{\mathrm{bg}}=0.2$, $w_{\mathrm{c}}=0.02$ and
$w_{\mathrm{v}}=0.01$. 
These weights were determined empirically.

\subsection{Downstream heads and language projector}
\label{app:heads}
The classification and the part segmentation heads share the same two-layer MLP architecture where each hidden layer is followed by batch normalization, a ReLU, and dropout.
The classifier head reads the embeddings and has an output dim of $13$, which is the number of categories in ShapeNet. The segmentation head reads the embedding concatenated with the coordinates of a point and outputs the parts of one category: four for Airplane, Car, Chair and Lamp, and three for Table.

The language projector is a two-layer MLP, $1024 \to 2048 \to 4096$, which maps the embedding into the token space of
Llama-2-7B. Its output is a single token, enclosed by two tokens
\texttt{<point\_start>} and \texttt{<point\_end>}, added to the vocabulary.

\subsection{Extended language metrics}
\label{app:language_metrics}

\Cref{tab:language_brief,tab:language_detailed,tab:language_qa} report BLEU-1~\citep{bleu}, ROUGE-L~\citep{rouge}, and METEOR~\citep{meteor} metrics for brief description, detailed description, and question answering, next to the sentence-similarity metrics of \Cref{tab:language_compact}. These three metrics count the words the generated text shares with the reference, so a description that is right about the object but worded differently is penalized, while one that borrows the phrasing of the annotations is rewarded whether or not it is right. 

\begin{table}[h]
    \centering
    
\centering
\caption{\textbf{Language evaluation on ShapeNeRF-Text -- Brief Description (\%).}}
\label{tab:language_brief}
\resizebox{\textwidth}{!}{%
\begin{tabular}{llcccccccccc}
\toprule
\multirow{2}{*}{Method} & \multirow{2}{*}{Projector trained on} & \multicolumn{2}{c}{BLEU-1} & \multicolumn{2}{c}{ROUGE-L} & \multicolumn{2}{c}{METEOR} & \multicolumn{2}{c}{SBERT} & \multicolumn{2}{c}{SimCSE} \\
\cmidrule(lr){3-4} \cmidrule(lr){5-6} \cmidrule(lr){7-8} \cmidrule(lr){9-10} \cmidrule(lr){11-12}
 & & NeRF & 3DGS & NeRF & 3DGS & NeRF & 3DGS & NeRF & 3DGS & NeRF & 3DGS \\
\midrule
nf2vec            & NeRF  & 44.94 & \textemdash              & 45.74 & \textemdash              & 44.37 & \textemdash              & 75.96 & \textemdash              & 77.20 & \textemdash              \\
ShapeSplat-GMAE   & 3DGS  & \textemdash     & 45.61          & \textemdash     & 46.24          & \textemdash     & 45.03          & \textemdash     & 76.09          & \textemdash     & 77.11          \\
UniGS             & 3DGS  & \textemdash     & \textbf{48.72} & \textemdash     & \textbf{50.13} & \textemdash     & \textbf{48.95} & \textemdash     & \textbf{80.62} & \textemdash     & \textbf{81.62} \\
\model{}          & NeRF  & 46.57          & 46.53 & \textbf{47.67} & 47.91 & \textbf{46.33} & 46.42 & \textbf{77.93} & 77.96 & \textbf{79.03} & 79.14 \\
\model{}          & 3DGS  & \textbf{46.59} & 46.77 & 47.59          & 47.91 & 46.19          & 46.66 & 77.51          & 77.95 & 78.59          & 79.09 \\
\bottomrule
\end{tabular}%
}

\centering
\caption{\textbf{Language evaluation on ShapeNeRF-Text -- Detailed Description (\%).}}
\label{tab:language_detailed}
\resizebox{\textwidth}{!}{%
\begin{tabular}{llcccccccccc}
\toprule
\multirow{2}{*}{Method} & \multirow{2}{*}{Projector trained on} & \multicolumn{2}{c}{BLEU-1} & \multicolumn{2}{c}{ROUGE-L} & \multicolumn{2}{c}{METEOR} & \multicolumn{2}{c}{SBERT} & \multicolumn{2}{c}{SimCSE} \\
\cmidrule(lr){3-4} \cmidrule(lr){5-6} \cmidrule(lr){7-8} \cmidrule(lr){9-10} \cmidrule(lr){11-12}
 & & NeRF & 3DGS & NeRF & 3DGS & NeRF & 3DGS & NeRF & 3DGS & NeRF & 3DGS \\
\midrule
nf2vec            & NeRF  & 42.85 & \textemdash              & 37.69 & \textemdash              & 33.94 & \textemdash              & 78.77 & \textemdash              & 81.00 & \textemdash              \\
ShapeSplat-GMAE   & 3DGS  & \textemdash     & 42.78          & \textemdash     & 37.99          & \textemdash     & 33.95          & \textemdash     & 78.45          & \textemdash     & 80.37          \\
UniGS             & 3DGS  & \textemdash     & \textbf{44.58} & \textemdash     & \textbf{40.02} & \textemdash     & \textbf{35.83} & \textemdash     & \textbf{82.16} & \textemdash     & \textbf{84.16} \\
        
\model{}          & NeRF  & \textbf{43.45} & 43.32 & \textbf{38.76} & 38.52 & \textbf{34.65} & 34.60 & \textbf{79.74} & 79.84 & \textbf{81.75} & 81.94 \\
\model{}          & 3DGS  & 43.20          & 43.50 & 38.53          & 38.85 & 34.40          & 34.75 & 79.57          & 80.20 & 81.66          & 82.17 \\
\bottomrule
\end{tabular}%
}

\centering
\caption{\textbf{Language evaluation on ShapeNeRF-Text -- Single-Round QA (\%).}}
\label{tab:language_qa}
\resizebox{\textwidth}{!}{%
\begin{tabular}{llcccccccccc}
\toprule
\multirow{2}{*}{Method} & \multirow{2}{*}{Projector trained on} & \multicolumn{2}{c}{BLEU-1} & \multicolumn{2}{c}{ROUGE-L} & \multicolumn{2}{c}{METEOR} & \multicolumn{2}{c}{SBERT} & \multicolumn{2}{c}{SimCSE} \\
\cmidrule(lr){3-4} \cmidrule(lr){5-6} \cmidrule(lr){7-8} \cmidrule(lr){9-10} \cmidrule(lr){11-12}
 & & NeRF & 3DGS & NeRF & 3DGS & NeRF & 3DGS & NeRF & 3DGS & NeRF & 3DGS \\
\midrule
nf2vec            & NeRF  & 48.04 & \textemdash              & 55.12 & \textemdash              & 52.03 & \textemdash              & 81.96 & \textemdash              & 82.43 & \textemdash              \\
ShapeSplat-GMAE   & 3DGS  & \textemdash     & 48.57          & \textemdash     & 55.87          & \textemdash     & 52.46          & \textemdash     & 82.48          & \textemdash     & 82.98          \\
UniGS             & 3DGS  & \textemdash     & \textbf{49.14} & \textemdash     & \textbf{56.51} & \textemdash     & \textbf{53.00} & \textemdash     & \textbf{82.96} & \textemdash     & \textbf{83.49} \\

\model{}          & NeRF  & \textbf{48.91} & 48.57 & \textbf{56.09} & 55.90 & \textbf{52.72} & 52.51 & \textbf{82.51} & 82.53 & 83.08          & 83.13 \\
\model{}          & 3DGS  & 48.78          & 48.91 & 56.08          & 56.19 & 52.61          & 52.79 & \textbf{82.51} & 82.55 & \textbf{83.09} & 83.14 \\
\bottomrule
\end{tabular}%
}

\end{table}

Against the encoders that do not have language supervision before the projector stage, nf2vec on NeRF and ShapeSplat-GMAE on 3DGS, \model{} is ahead on every task and every metric. The margin is widest on brief description and narrowest on question answering, where the answers are short and the three encoders end up within a point of one another.

UniGS preserves the benefit of its caption pre-training, mirroring the trend seen at the sentence-level metrics: a clear lead on brief description, a narrower one on detailed description, and near parity on question answering.
As discussed in \Cref{sec:language}, its encoder is aligned to CLIP embeddings of the same annotations used here for language adaptation, so it is exposed to language in both stages, whereas \model{} sees it only in the second.

Cross-format transfer holds on these metrics as well. For a given \model{} row, the two evaluation columns stay closer together than the corresponding sentence-similarity columns, and \model{} trained on one format and evaluated on the other still outscores the specialist built for that format. Which representation the embedding is read from barely changes what the language model can say about the object.

\subsection{Segmentation qualitative results}
\label{app:segmentation_qualitative}

\begin{figure}[h]
    \centering
    \includegraphics[width=\linewidth]{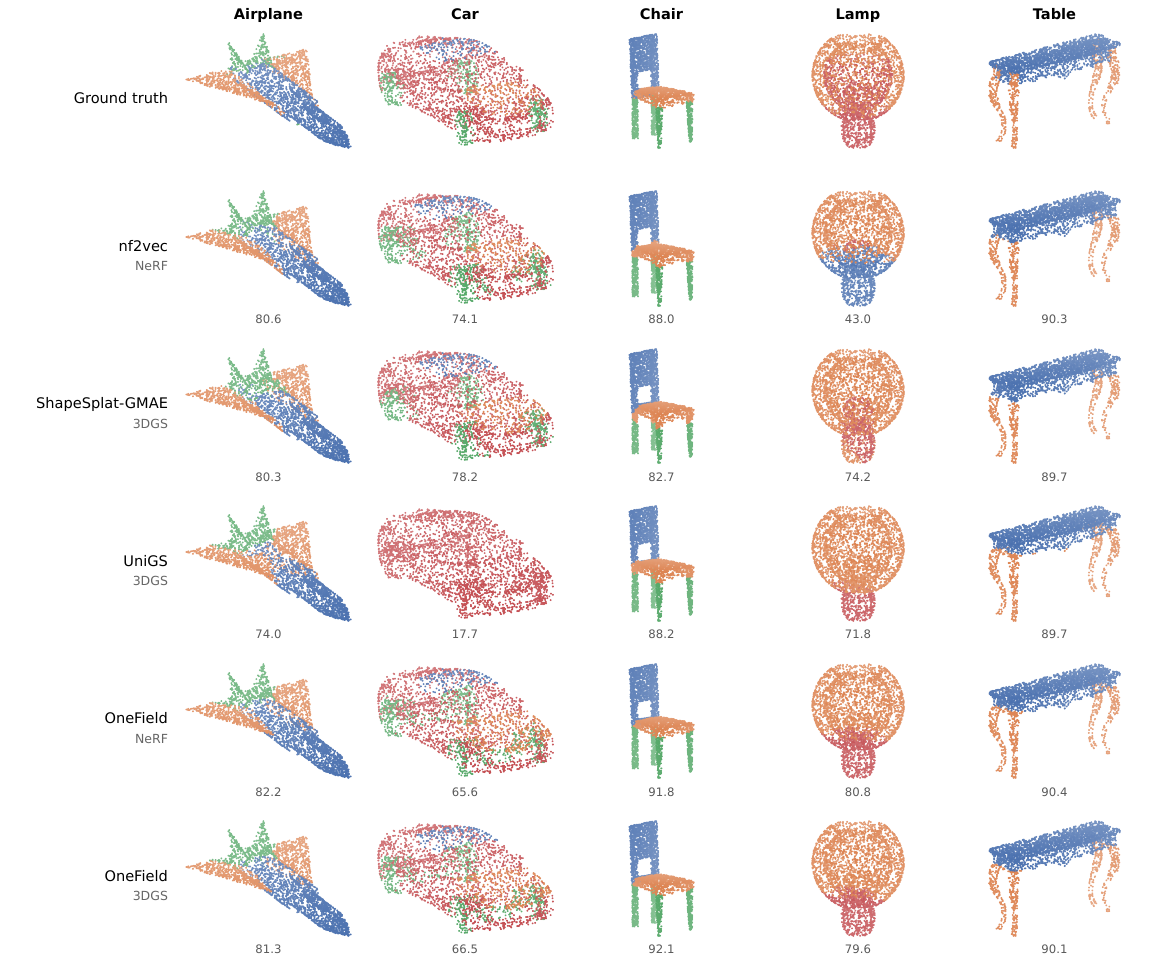}
    \caption{\textbf{Part segmentation, every encoder on the same objects.} Each row is a per-category head trained on that encoder's embeddings; numbers are per-shape mIoU. \model{} uses one NeRF-trained head for both of its rows, so the 3DGS row is segmented by a head that never saw that format.}
    \label{fig:segmentation_all}
\end{figure}

\Cref{fig:segmentation_all} compares part segmentation across methods on the same five objects, one for each ShapeNetPart category available in both formats. 

The three baselines fail in three different ways, and the difference is informative because the head is the same in all cases and sees nothing but a global embedding and a coordinate. 
UniGS collapses on Car: the whole shape is predicted as a single part, roof and wheels included. 
nf2vec fails on Lamp: the boundary is in a plausible place, but the parts on either side of it get the wrong identity. 
ShapeSplat-GMAE is imprecise: on Chair it recovers back, seat and legs, but the seat spills over the tops of the legs and the seat-back junction sits too low.

\model{} is the closest to the ground truth on four of the five objects. Its mistakes are slight boundary misalignments rather than collapsed or mislabeled parts.

\subsection{More examples from retrieval gallery}
\label{app:retrieval_qualitative}

\begin{figure}[h]
    \centering
    \includegraphics[width=0.96\linewidth]{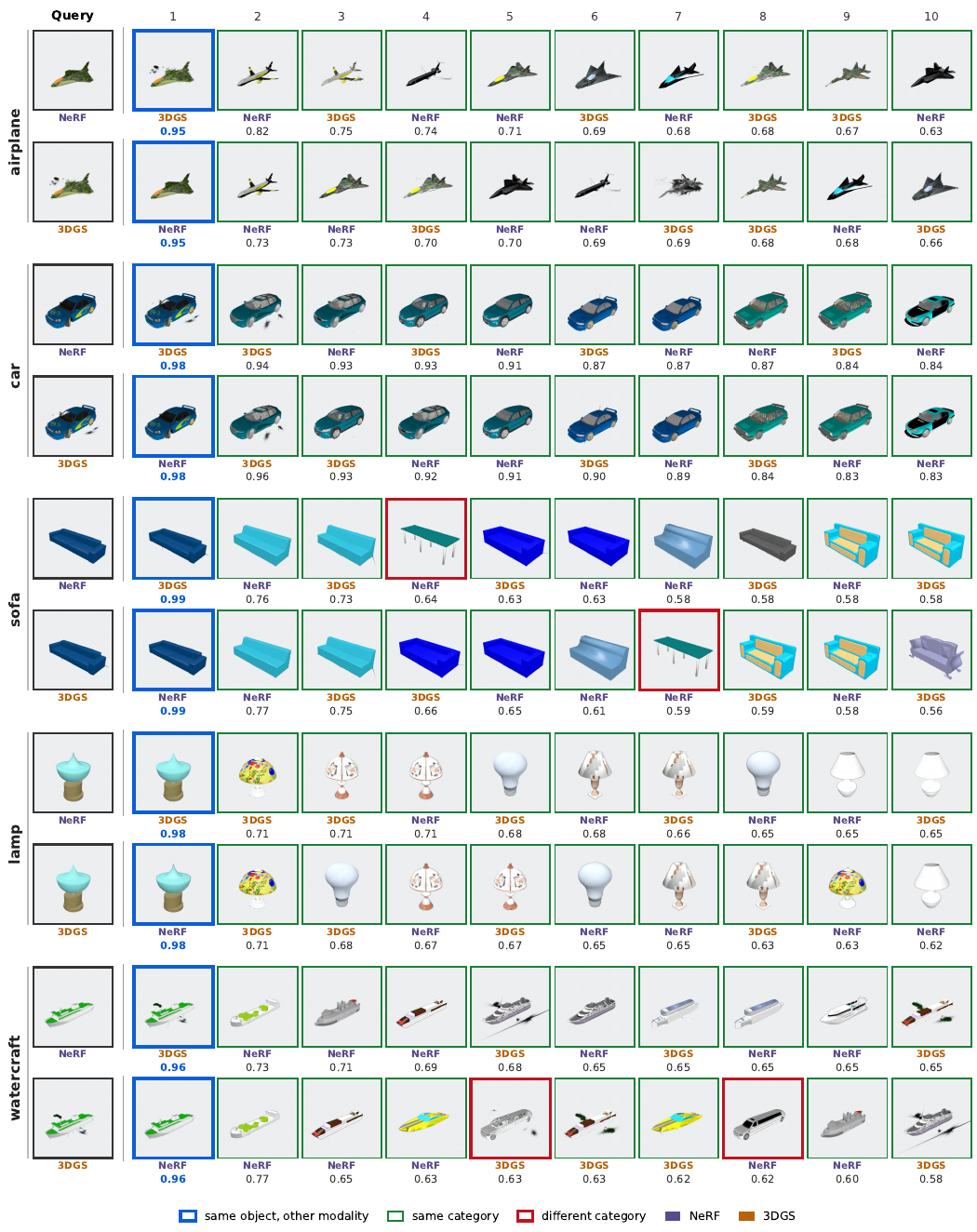}
    \caption{\textbf{Extended visualization of the retrieval gallery:} five test objects from five categories, each queried from its NeRF and from its 3DGS embedding against a mixed gallery containing both modalities. Tiles are ordered left to right by cosine similarity. The top-ranked item is always the same object recovered in the other modality, at a cosine of $0.95$ or above and clearly separated from the rest. Below rank~1, the two rows of an object list almost the same neighbors in almost the same order, the two modalities interleave throughout, and the retrieved objects repeat the geometry of the query and, for the car and the sofa, its color as well. The out-of-category hits (red) are a long low table among the sofas and two stretch limousines among the watercraft.}
    \label{fig:retrieval_qualitative_extended}
\end{figure}

\Cref{fig:retrieval_qualitative_extended} shows an extended retrieval gallery for \model{}: five objects drawn from five different categories, each queried from both of its modalities against the same mixed gallery used in \Cref{sec:retrieval}. What \Cref{fig:retrieval} shows is not particular to that object. In all ten rows, rank~1 is the counterpart of the query in the other modality, with a cosine between $0.95$ and $0.99$ and with a visible margin over rank~2, and the two rows of an object are almost the same list in almost the same order. Roughly half of the retrieved tiles are NeRFs and half are 3DGS in every block, so the ranking is not sorted by format.

\subsection{Qualitative examples of NeRF and 3DGS}
\label{sec:qual_nerf_gs}

\begin{figure}[h]
    \centering
    \includegraphics[width=0.95\linewidth]{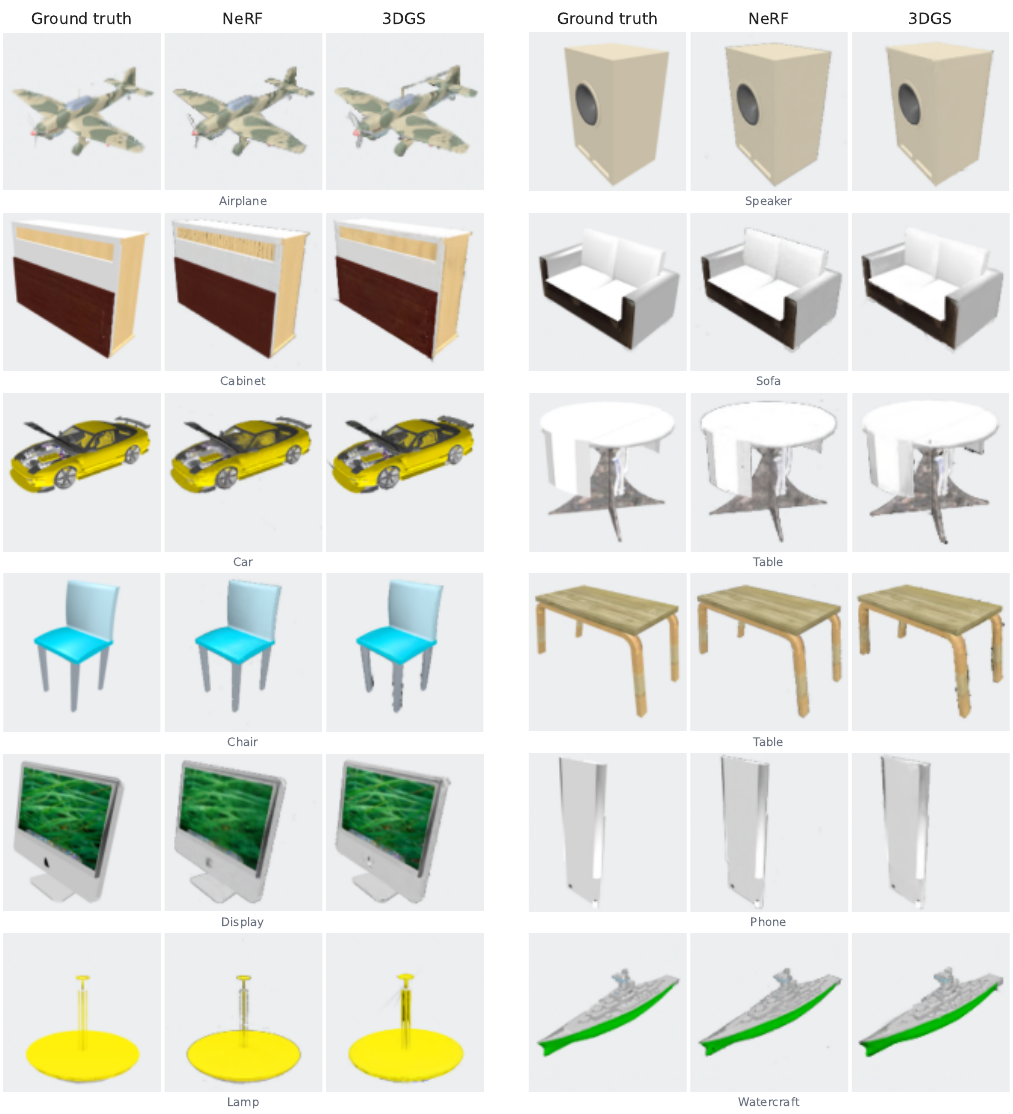}
    \caption{\textbf{NeRF and 3DGS rendered views:} Twelve random objects; each view is from one of its own training cameras.}
    \label{fig:gallery}
\end{figure}

\Cref{fig:gallery} presents some qualitative examples of what our NeRFs and 3DGS look like next to one of the views they were fitted on. Each object appears from one of its $36$ training views: the dataset image, then its NeRF and its 3DGS rendered from the camera that produced that image, so the three tiles of a row differ only in representation. All fits are faithful to their ground truth.

\subsection{View sampling robustness}
\label{app:view_robustness}

Every object in our dataset is fitted twice from the same $36$ images, so the NeRF and the 3DGS of an object are reconstructions of exactly the same views. We therefore verify that the encoder places the two formats close to each other because they describe the same object, and not because they were fitted from the same pixels. 

We refit both representations from scratch on $100$ random objects of the ShapeNet test split from controlled subsets of the $36$ views, and measure the cosine similarity between the NeRF and the 3DGS embedding of each object.
\Cref{tab:view_sampling} reports the three settings. 
When both formats are refitted on the $18$ even views, the similarity is $0.829$. 
When the NeRFs fitted on the even views are compared to the 3DGS refitted on the $18$ odd views, so that the two formats share no views at all, the similarity is $0.832$. 
The paired per-object difference is $-0.003 \pm 0.002$. 

Making the two view sets disjoint therefore costs nothing: the drop from the $0.936$ of the full $36$ views is caused by halving the number of views, which degrades both reconstructions equally, and not by the two formats seeing different images.

\begin{table}[h]
\centering
\small
\caption{\textbf{View-sampling robustness.} Each object's NeRF and 3DGS are refit from
controlled subsets of its 36 views; we report mean per-object cosine
similarity between the two embeddings}

\begin{tabular}{llcc}
\toprule
 \multirow{2}{*}{Scenario} & \multicolumn{2}{c}{Training views} & \multirow{2}{*}{Cosine sim.} \\
\cmidrule(lr){2-3}
 & NeRF & 3DGS & \\
\midrule
Full density, same views     & 36 even+odd & 36 even+odd & $0.936 \pm 0.110$ \\
\addlinespace[2pt]
Half density, same views     & 18 even     & 18 even     & $0.829 \pm 0.172$ \\
Half density, disjoint views & 18 even     & 18 odd      & $0.832 \pm 0.169$ \\
\bottomrule
\end{tabular}

\label{tab:view_sampling}
\end{table}

\subsection{Mixing datasets released in different formats}
\label{app:mixing_dataset}

NeRF and 3DGS are both common formats for 3D assets, and public datasets are released in one or the other: ShapeNeRF-Text~\citep{amaduzzi2024llana} and ObjaNeRF-Text~\citep{amaduzzi2025objanerf} provide NeRFs, while ShapeSplat~\citep{shapesplat} provides 3DGS. Existing encoders read only one format. In such cases, the assets in the other format must be either discarded or converted. Converting means rendering views of each object and fitting it again in the target format, which is expensive at scale. Moreover, when the original images are not available, a set of viewpoints must be chosen to render training images that allow an accurate fit, which is cumbersome to do for every object or scene. \model{} removes this trade-off: each asset is encoded from its native format into a shared space, so any model trained on top of it (e.g., a classifier, a segmentation head or a language model) can pool training data from both formats and works on both formats at test time.

\begin{table}[h]
\small
\centering
\setlength{\tabcolsep}{3pt}
\caption{\textbf{Classification with the training data split across formats.}
Each training object is given in only one format, at the NeRF:3DGS ratio of the column.
Single-format encoders train on the objects in their own format, \model{} on all of them.
Accuracy (\%) on the ShapeNet test split, per test format; bold marks the best result per column.
}
\label{tab:modality_mix}

\begin{tabular*}{\textwidth}{@{\extracolsep{\fill}}llccccccccc@{}}
\toprule
\multirow{2}{*}{Tested on} & \multirow{2}{*}{Method} & \multicolumn{9}{c}{Percentage of NeRF\,:\,3DGS in the training set} \\
\cmidrule(lr){3-11}
& & 99:1 & 95:5 & 90:10 & 75:25 & 50:50 & 25:75 & 10:90 & 5:95 & 1:99 \\
\midrule
\multirow{2}{*}{NeRF} & nf2vec & 91.33 & 91.41 & 91.23 & 91.46 & 90.50 & 89.69 & 88.45 & 87.62 & 78.63 \\
 & \model{} & \textbf{93.58} & \textbf{93.56} & \textbf{93.46} & \textbf{93.41} & \textbf{93.61} & \textbf{93.48} & \textbf{93.33} & \textbf{93.46} & \textbf{93.33} \\
\midrule
\multirow{2}{*}{3DGS} & ShapeSplat-GMAE & 62.38 & 83.75 & 85.73 & 88.63 & 89.87 & 90.37 & 90.45 & 90.60 & 90.78 \\
 & \model{} & \textbf{93.61} & \textbf{93.73} & \textbf{93.71} & \textbf{93.73} & \textbf{93.73} & \textbf{93.91} & \textbf{93.89} & \textbf{94.21} & \textbf{93.91} \\
\bottomrule
\end{tabular*}
\end{table}

We test this capability with classification on ShapeNet. Each of the $31{,}718$ training objects is given in only one format, either NeRF or 3DGS but never both. To this end, we build multiple training sets with NeRF:3DGS percentage ratios ranging from 99:1 to 1:99, while the test set is complete in both formats. The single-format baselines can train only on the objects in their own format, down to $317$ objects at the 1\% end, while \model{} trains on all of them.

Table~\ref{tab:modality_mix} reports the results. The baselines lose accuracy as their share of the data shrinks: ShapeSplat-GMAE drops by $27.49$ points, from $89.87$ at 50:50 to $62.38$ at 99:1, and nf2vec by $11.87$ points, from $90.50$ to $78.63$ at 1:99. \model{} stays between $93.33$ and $94.21$ on both formats at every ratio, with a spread of $0.28$ points on NeRF and $0.60$ on 3DGS. The limit case, with all training data in a single format, is in Table~\ref{tab:classification}: a head trained only on NeRF embeddings reaches $93.48$ on 3DGS, against $93.66$ when trained on 3DGS. Thanks to the shared space of \model{}, the mix of formats in the training data barely affects accuracy.

\subsection{Robustness to fits of different quality}
NeRF and 3DGS fitted to the same images can converge to reconstructions of different quality.
We test robustness of \model{} to see if it can still aligns the two formats when there is a difference in rendering quality.

For every test object, we measure the PSNR of its NeRF and 3DGS fits against the training views, and we compare the $100$ pairs with the largest PSNR gap between the two formats against the $100$ pairs with the smallest gap. On ShapeNet, the largest-gap pairs differ by $14.0$\,dB on average, yet the cosine similarity between their embeddings is $0.963$, against $0.960$ for the smallest-gap pairs, and NeRF-to-3DGS retrieval reaches an R@1 of $96$, against $94$. On Objaverse, the largest-gap pairs differ by $11.2$\,dB on average; the cosine similarity is $0.958$, against $0.952$, and R@1 is $99$ in both cases.

Hence, even when one format converges to a much better reconstruction than the other, the alignment between the two embeddings does not degrade: cosine similarity and retrieval accuracy are on par with those of the pairs with the most similar reconstruction quality. Therefore, \model{} is robust to differences in fit quality between the two formats.

\subsection{Rendering from the shared decoder}
\begin{figure}[h]
\centering
\includegraphics[width=1\linewidth]{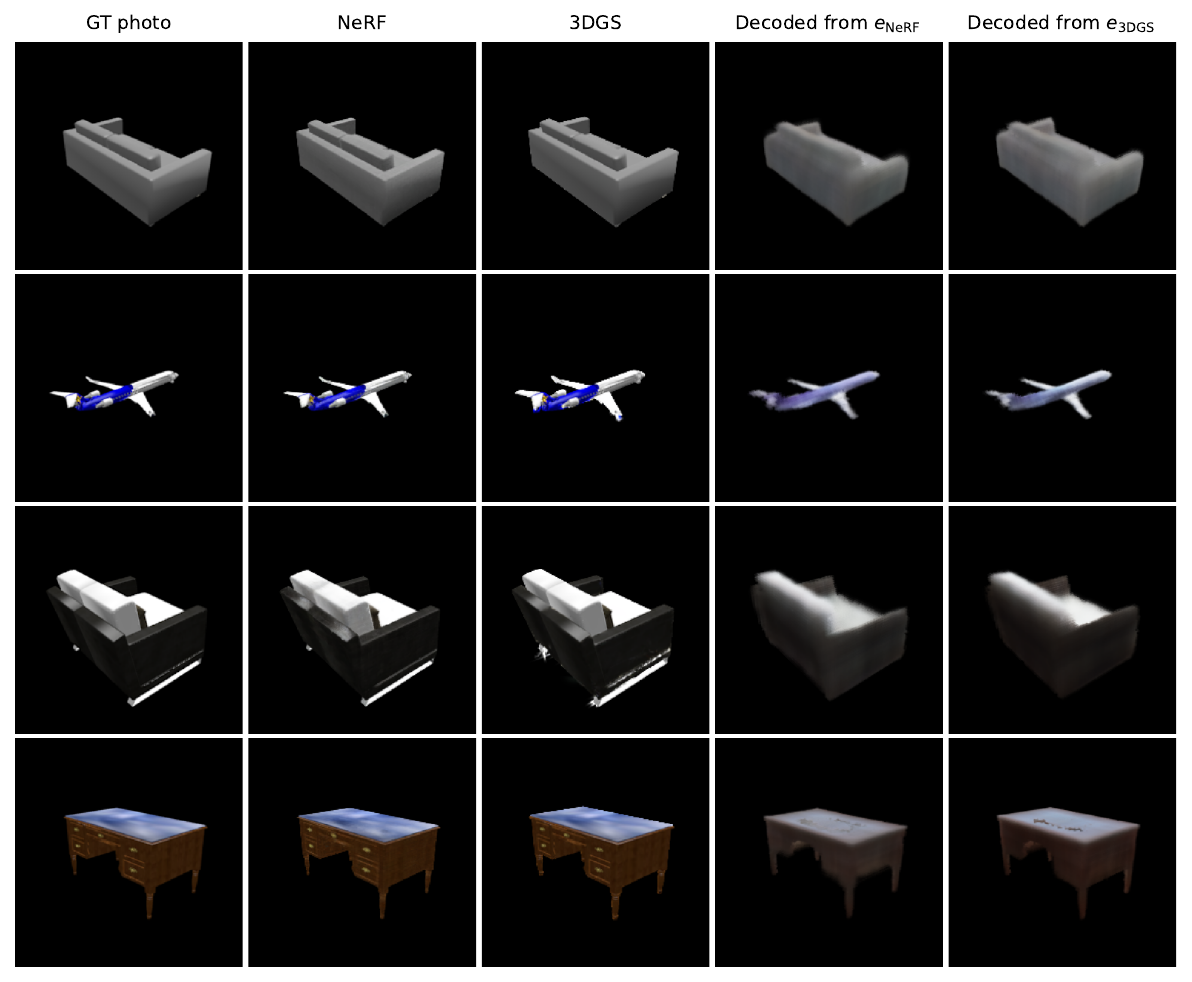}
\caption{\textbf{Qualitative reconstructions from the shared embedding.} Qualitative comparison between ground-truth image, original NeRF and 3DGS, and the shared decoder applied to the embedding of each format.}
\label{fig:recon}
\end{figure}

The shared decoder of \model{} is a training device, not a reconstruction module: it forces the embedding to retain the geometry and coarse appearance of the object and without it every downstream task degrades (\Cref{app:decoder_ablation}). During inference, the decoder is dropped and every task runs on the embedding alone; whenever views of the object are needed, they can be rendered from the original NeRF or 3DGS.

\begin{wraptable}[10]{r}{0.52\textwidth}
\vspace{-20pt}
\small
\centering
\setlength{\tabcolsep}{2pt}
\caption{Renders of the original fits and of the shared decoder applied to the embedding of each format}
\label{tab:recon}
\resizebox{\linewidth}{!}{%
\begin{tabular}{lcccccc}
\toprule
\multirow{2}{*}{Method} & \multicolumn{3}{c}{ShapeNet} & \multicolumn{3}{c}{Objaverse} \\
\cmidrule(lr){2-4} \cmidrule(lr){5-7}
& PSNR$\uparrow$ & SSIM$\uparrow$ & LPIPS$\downarrow$ & PSNR$\uparrow$ & SSIM$\uparrow$ & LPIPS$\downarrow$ \\
\midrule
NeRF original & 35.51 & 0.986 & 0.022 & 32.44 & 0.960 & 0.049 \\
NeRF decoded  & 22.82 & 0.884 & 0.207 & 21.69 & 0.832 & 0.301 \\
\midrule
3DGS original & 31.05 & 0.980 & 0.034 & 35.71 & 0.985 & 0.013 \\
3DGS decoded  & 23.55 & 0.891 & 0.198 & 22.24 & 0.838 & 0.292 \\
\bottomrule
\end{tabular}%
}
\end{wraptable}

In this experiment, for held-out objects, we render the original NeRF and 3DGS and the fields decoded from their embeddings from the same views, and compare them against the ground-truth images (\Cref{tab:recon}). 
As expected, the decoded renders have a lower PSNR.

This is motivated by the fact that the original fit is a field optimized for a single object and stored in its full set of parameters, whereas the \model{} embedding is a single compact vector produced by an encoder shared across all objects. \Cref{fig:recon} shows that the fields decoded from our embedding preserve the coarse shape of each object, while fine details are blurred. 

What matters for \model{} is not the quality of these renders, but whether the embedding carries the information that downstream tasks need. The results in the main paper show that it does. The shared embedding performs strongly on all tasks, including the fine-grained ones, such as part segmentation and language tasks, where the model must recover part-level structure and textual properties of the object, not only its global shape. The decoder is not needed for any of them.

\subsection{Comparison with a unified field-sampling baseline}
\label{app:field_baseline}

Both NeRF and 3DGS describe spatially queryable fields: each can be queried for density and color at any 3D location. 
A unified representation can therefore be obtained by sampling comparable spatial attributes from both representations at the same locations and processing them with a single shared 3D encoder, without format-specific encoders. 
We implement this field-sampling baseline and compared it with \model{}. Both representations are queried in the same frame on a shared $16\times16\times16$ grid covering the object, for a total of $4{,}096$ cells. Each cell is subdivided into a regular $4\times4\times4$ sub-grid, and both the NeRF and the 3DGS are queried at these same $64$ locations. Their occupancy and color are averaged into one point per cell. 
Both point clouds are encoded by a single shared Point Transformer~\citep{zhao2021point} of comparable size to one of our encoders. Everything else is identical to our method: data and splits, the SigLIP and VICReg losses, the decoder with its rendering target, and the training schedule.

\begin{table}[h]
\small
\setlength{\tabcolsep}{3pt}
\begin{minipage}[t]{0.60\textwidth}
\centering
\caption{Comparison with Field-sampling baseline: cross-format retrieval. Recall@$K$ (\%) on the ShapeNet test split, with an other-format or mixed gallery.}

\label{tab:retrieval_field_baseline}
\resizebox{\linewidth}{!}{%
\begin{tabular}{llcccccc}
\toprule
\multirow{2}{*}{Gallery} & \multirow{2}{*}{Method} & \multicolumn{3}{c}{NeRF query} & \multicolumn{3}{c}{3DGS query} \\
\cmidrule(lr){3-5} \cmidrule(lr){6-8}
& & R@1 & R@5 & R@10 & R@1 & R@5 & R@10 \\
\midrule
\multirow{2}{*}{Other-format} & \model{} & \textbf{92.29} & \textbf{99.19} & \textbf{99.72} & \textbf{91.61} & \textbf{98.76} & \textbf{99.44} \\
& Field-sampling PT & 54.60 & 80.37 & 87.67 & 53.84 & 79.89 & 87.49 \\
\midrule
\multirow{2}{*}{Mixed} & \model{} & \textbf{89.69} & \textbf{98.08} & \textbf{99.19} & \textbf{87.87} & \textbf{97.60} & \textbf{98.76} \\
& Field-sampling PT & 47.60 & 72.21 & 81.00 & 46.66 & 71.42 & 80.17 \\
\bottomrule
\end{tabular}%
}
\end{minipage}%
\hfill
\begin{minipage}[t]{0.35\textwidth}
\centering
\caption{Comparison with Field-sampling baseline: classification. Accuracy (\%) on ShapeNet test.}
\label{tab:classification_field_baseline}
\resizebox{\linewidth}{!}{%
\begin{tabular}{llcc}
\toprule
\multirow{2}{*}{Head trained on} & \multirow{2}{*}{Method}
  & \multicolumn{2}{c}{Accuracy} \\
\cmidrule(lr){3-4}
& & NeRF & 3DGS \\
\midrule
\multirow{2}{*}{NeRF} & \model{} & \textbf{93.56} & \textbf{93.48} \\
& Field-sampling PT & 90.90 & 90.98 \\
\midrule
\multirow{2}{*}{3DGS} & \model{} & \textbf{93.56} & \textbf{93.66} \\
& Field-sampling PT & 90.50 & 90.73 \\
\bottomrule
\end{tabular}%
}
\end{minipage}
\end{table}

\begin{table}[h]
\centering
\caption{Comparison with Field-sampling baseline: part segmentation. mIoU (\%) on the ShapeNetPart test split.}
\label{tab:segmentation_field_baseline}
\resizebox{\textwidth}{!}{%
\begin{tabular}{llcccccccccccc}
\toprule
\multirow{2}{*}{Head trained on} & \multirow{2}{*}{Method} & \multicolumn{2}{c}{Airplane} & \multicolumn{2}{c}{Car} & \multicolumn{2}{c}{Chair} & \multicolumn{2}{c}{Lamp} & \multicolumn{2}{c}{Table} & \multicolumn{2}{c}{Mean} \\
\cmidrule(lr){3-4} \cmidrule(lr){5-6} \cmidrule(lr){7-8} \cmidrule(lr){9-10} \cmidrule(lr){11-12} \cmidrule(lr){13-14}
 & & NeRF & 3DGS & NeRF & 3DGS & NeRF & 3DGS & NeRF & 3DGS & NeRF & 3DGS & NeRF & 3DGS \\
\midrule
\multirow{2}{*}{NeRF} & \model{} & \textbf{76.95} & \textbf{77.11} & \textbf{62.00} & \textbf{62.07} & \textbf{86.82} & \textbf{87.11} & \textbf{74.45} & \textbf{74.50} & \textbf{79.16} & \textbf{79.30} & \textbf{75.88} & \textbf{76.02} \\
& Field-sampling PT & 73.37 & 72.86 & 51.48 & 50.48 & 82.33 & 82.73 & 71.94 & 70.80 & 76.04 & 75.61 & 71.03 & 70.50 \\
\midrule
\multirow{2}{*}{3DGS} & \model{} & \textbf{76.39} & \textbf{77.31} & \textbf{61.85} & \textbf{62.62} & \textbf{86.64} & \textbf{87.41} & \textbf{74.72} & \textbf{74.90} & \textbf{78.74} & \textbf{79.04} & \textbf{75.67} & \textbf{76.26} \\
& Field-sampling PT & 72.50 & 74.40 & 51.78 & 52.12 & 81.36 & 82.68 & 71.42 & 71.00 & 76.19 & 76.23 & 70.65 & 71.29 \\
\bottomrule
\end{tabular}%
}
\end{table}

Tables~\ref{tab:retrieval_field_baseline}, \ref{tab:classification_field_baseline} and~\ref{tab:segmentation_field_baseline} report the results on ShapeNet. On classification and part segmentation, the baseline is about $3$ and $5$ points below OneField, respectively, so the shared 3D encoder still captures the coarse geometry from both representations. However, it does not align well the NeRF and the 3DGS embeddings of the same object. Indeed, cross-format retrieval fails. R@1 drops to $54.60$/$53.84$ (NeRF$\rightarrow$3DGS / 3DGS$\rightarrow$NeRF), against $92.29$/$91.61$ for OneField, and to $47.60$/$46.66$ against $89.69$/$87.87$ with the mixed gallery. The baseline never accesses the NeRF and 3DGS representations themselves. It only sees a coarse point cloud sampled from each field, which discards the NeRF weights and the Gaussian parameters. As a result, it cannot produce matching embeddings for the NeRF and the 3DGS of the same object. OneField instead encodes each representation natively with its own encoder and learns the alignment directly, which shows the necessity of separate encoders.

\subsection{Sensitivity to function-preserving permutations}
\label{app:perm_robustness}
Permuting the hidden neurons of an MLP, together with the corresponding rows and columns of the adjacent weight matrices, yields a network that computes exactly the same function. Since our encoder processes raw weights, it is not invariant to these permutations, and we measure how much its embeddings change. We apply random function-preserving permutations to the NeRFs of the ShapeNet test split and compare the resulting embeddings with those of the original NeRFs. The 3DGS embeddings are left unchanged.

Permuting one hidden layer gives an average cosine similarity of $0.95 \pm 0.05$ to the clean embedding, and classification accuracy drops by $0.8$ points, from $93.6\%$ to $92.8 \pm 0.1\%$. Permuting the first two hidden layers gives a cosine similarity of $0.86 \pm 0.10$ and a classification accuracy of $89.7 \pm 0.2\%$, a drop of $3.9$ points. Permuting all three hidden layers gives $0.64 \pm 0.18$ cosine similarity and $88.6 \pm 0.3\%$ classification accuracy, a drop of $5.0$ points.

Retrieval is more sensitive than classification. NeRF-to-3DGS R@1 falls from $92.3$ to between $79.1$ and $84.6$ when one layer is permuted, to $60.0$ with two layers, and to $20.1$ when permuting all three.

Classification is therefore largely preserved under permutation, whereas cross-format retrieval is more sensitive. Permutation augmentation during training is a natural way to reduce this sensitivity, which could be explored in future work.

\end{document}